\documentclass[11pt]{article}
\usepackage{style/bennufork}

\title{\vspace{-1.2em}{\Large\bfseries \method{}: Scaling Agent Forks at Development Time for LLM-Free Robot Policies}}
\author{%
  \normalsize Zheng Sun$^{*}$ \quad Ge Wang$^{*}$ \quad Mingkai Jia$^{*}$ \quad Ziyue Zhu$^{*\dagger}$ \\[0.15em]
  \normalsize Rui Zhang \quad Qiang He \quad Zhiqi Xiao \quad Yi Zhong \quad Quanxing Pan \quad Ye Tian \quad Lin Shao$^{\ddagger}$}
\date{}

\begin{document}
\maketitle
\thispagestyle{fancy}
{\renewcommand{\thefootnote}{}\footnotetext{\hspace{-1.8em}\scriptsize $^{*}$Equal contribution \quad $^{\dagger}$Project leader \quad $^{\ddagger}$Corresponding author}}

\begin{figure}[h]
\centering
\resizebox{\textwidth}{!}{\input{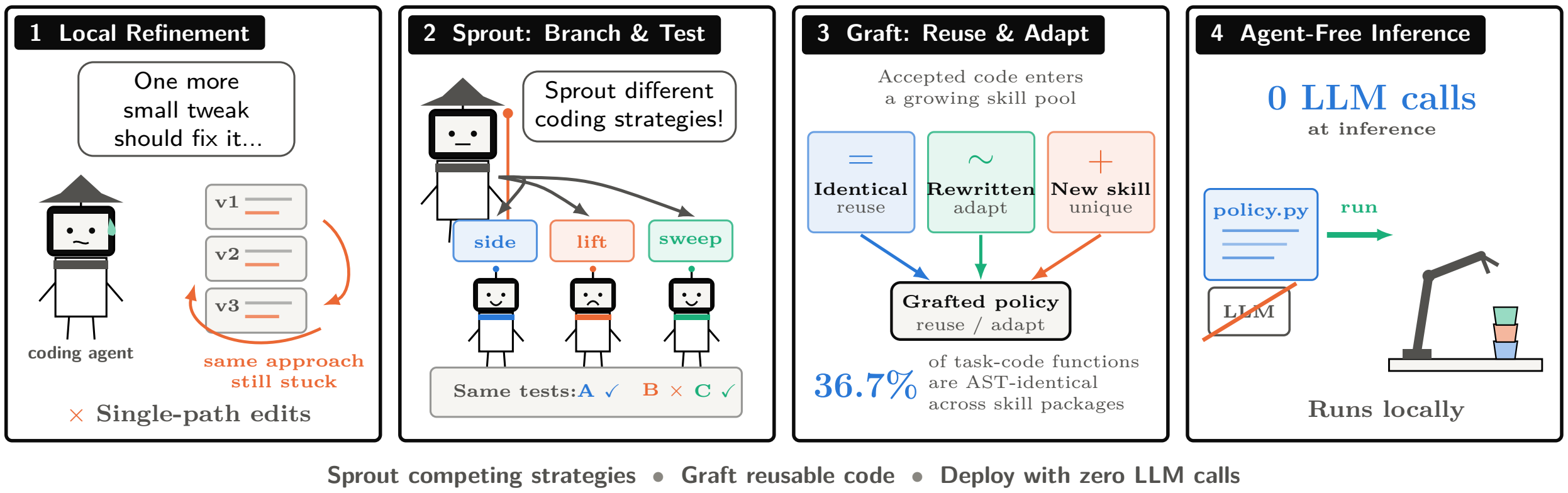}}
\caption{\textbf{Sprout-and-Graft in four panels.}
(1) \textbf{Local refinement:} Repeatedly tweaking a single approach can trap coding agents in a local optimum.
(2) \textbf{Sprout:} Coding agents explore diverse strategies in parallel, testing competing hypotheses against the current policy.
(3) \textbf{Graft:} Candidates that pass a pre-registered paired gate are integrated into reusable robot skills through shared functions, adapted implementations, and independent task-specific code. Across skill packages, 36.7\% of task-code functions have identical implementations.
(4) \textbf{Agent-free inference:} The resulting robot policies execute directly as code, with zero LLM or VLM calls at inference.}
\label{fig:teaser}
\end{figure}

\begin{abstractbox}
\small
The strongest entries on robot manipulation benchmarks spend their compute at inference, calling a large model at every step. We spend it at development time instead: coding agents write the robot controllers, and we scale per-task effort by \emph{forking} parallel agent sessions.
Under our protocol, \textbf{\sg{}}, each task is owned by a long-running \emph{trunk} session; when it stalls, fresh agents (\emph{sprouts}) are forked from its frozen code with distinct briefs  and told to treat the trunk's conclusions as testable hypotheses.
Because simulator noise lets a lucky run masquerade as a better idea, a sprout is \emph{grafted} back only if it clears a paired, interleaved gate pre-registered before the round begins.
Over twelve rounds and about 17{,}000 simulator batches, 147 sprouts ran and 31 were grafted.
The resulting frozen code forms \textbf{\method{}}, a robot policy that makes \textbf{no LLM or VLM calls at inference} and reads only the official observation.
In a self-test on the public seed-2 layouts under the official protocol across all 54 RoboDojo task variants, \method{} reaches a score of 86.4 and a success rate of 81.0\%, outperforming the best official entry (74.2 / 68.9\%).
The same loop transfers to a physical dual-arm robot: agents iterate in a simulator rebuilt from one demonstration of the real scene~\citep{sun2026reset}, and the frozen controllers execute directly on the real arms.

\par\smallskip
{\color{bfblue!40}\rule{\linewidth}{0.4pt}}\par\smallskip
\centering\footnotesize
\mbox{%
\bflink{\bficonweb}{https://embodion.github.io/BennuFork/}{\textbf{Project page:} \texttt{embodion.github.io/BennuFork}}\hspace{2.5em}%
\bflink{\bficoncode}{https://github.com/Embodion/BennuFork}{\textbf{Code:} \texttt{github.com/Embodion/BennuFork}}}
\end{abstractbox}

\section{Introduction}
\label{sec:intro}

\begin{flushright}
\begin{minipage}{0.72\textwidth}\raggedleft\small
\includegraphics[height=0.95em]{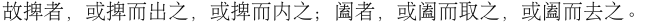}\\[3pt]
\emph{To open is to send forth or to take in; to close is to keep or to cast away.}\\[1pt]
{\color{bfink2}--- \emph{Guiguzi}, ``Bai He'' (Opening and Closing)}
\end{minipage}
\end{flushright}

\begin{figure}[!t]
\centering
\includegraphics[width=\textwidth]{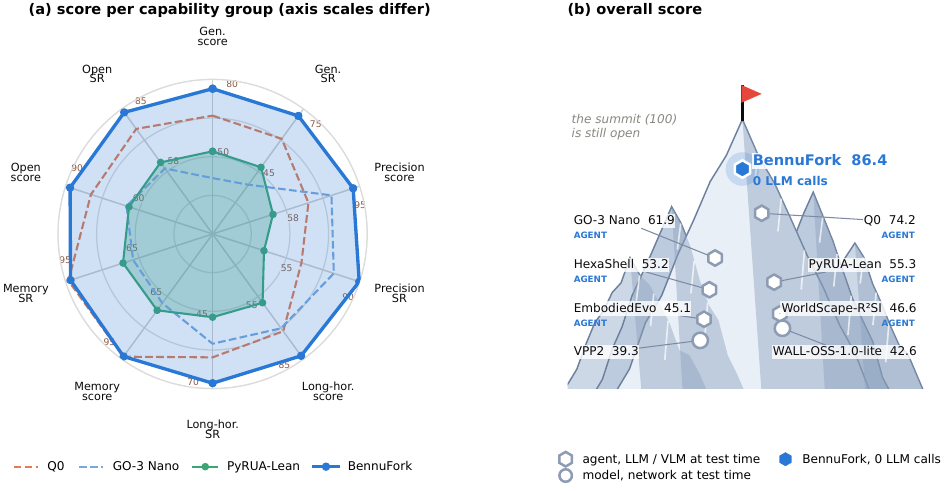}
\caption{\textbf{\method{} at a glance.} (a) Score per capability group of \method{} ($^\dagger$) and the five top official entries. (b) Overall score of \method{} and the top eight official entries: every other entry runs a foundation model at test time, while \method{} makes no LLM or VLM calls. $^\dagger$Not an official evaluation (\cref{sec:exp-protocol}).}
\label{fig:glance}
\end{figure}

Coding agents can now write robot controllers good enough to compete on RoboDojo~\citep{chen2026robodojo,si2026pyrua,gao2026hexashell,li2026embodiedevo,physicalrsi2026}.
Most strong entries, however, keep a large model in the loop at test time and pay for it at every step of every episode (\cref{fig:glance}b).
We ask the opposite question: what happens if all of that compute is spent at development time by scaling the number of coding agents working on each task, leaving nothing but plain code at inference?

The natural starting point is to assign one long-running coding agent per task in an iterative improvement loop. Yet watching dozens of such loops run for weeks, we saw them stall less often from a lack of coding skill than from a lack of perspective.
An agent that owns a controller keeps refining the approach it started with; each new attempt is a small variation of the last.
When a failure resists, the explanation hardens into a verdict---``contact physics'', ``out of reach'', or ``a depth limit''---and the agent stops looking.
Several such verdicts in our own runs were wrong: in coin depositing, the agent that owned the task had attributed 82 of 88 failures to sub-millimeter contact physics, whereas a fresh session that re-read the same logs traced them to an off-center grasp point instead (\cref{sec:exp-sg}).
Human teams have an old remedy: bring in fresh eyes, let several  try different approaches in parallel, and keep what works. For autoresearch agents, forking into fresh-context trajectories has recently been shown to escape similar ``idea basins''~\citep{cai2026forkflush}.

Doing this with agents in robotics raises a second problem: evaluation noise.
Robot simulation is noisy enough that a single run cannot tell a better idea from a lucky one: two runs with identical code already differ in 36--94\% of pixels before the first action, and one program on the same three layouts scored batch means of 10, 43, 100, and 10 across four repeats (\cref{sec:noise}).
If parallel agents each judge their own changes, scaling exploration multiplies false positives alongside genuine improvements. Parallel exploration therefore needs a referee that the explorers cannot influence.

\begin{figure}[!htbp]
\centering
\resizebox{\textwidth}{!}{\input{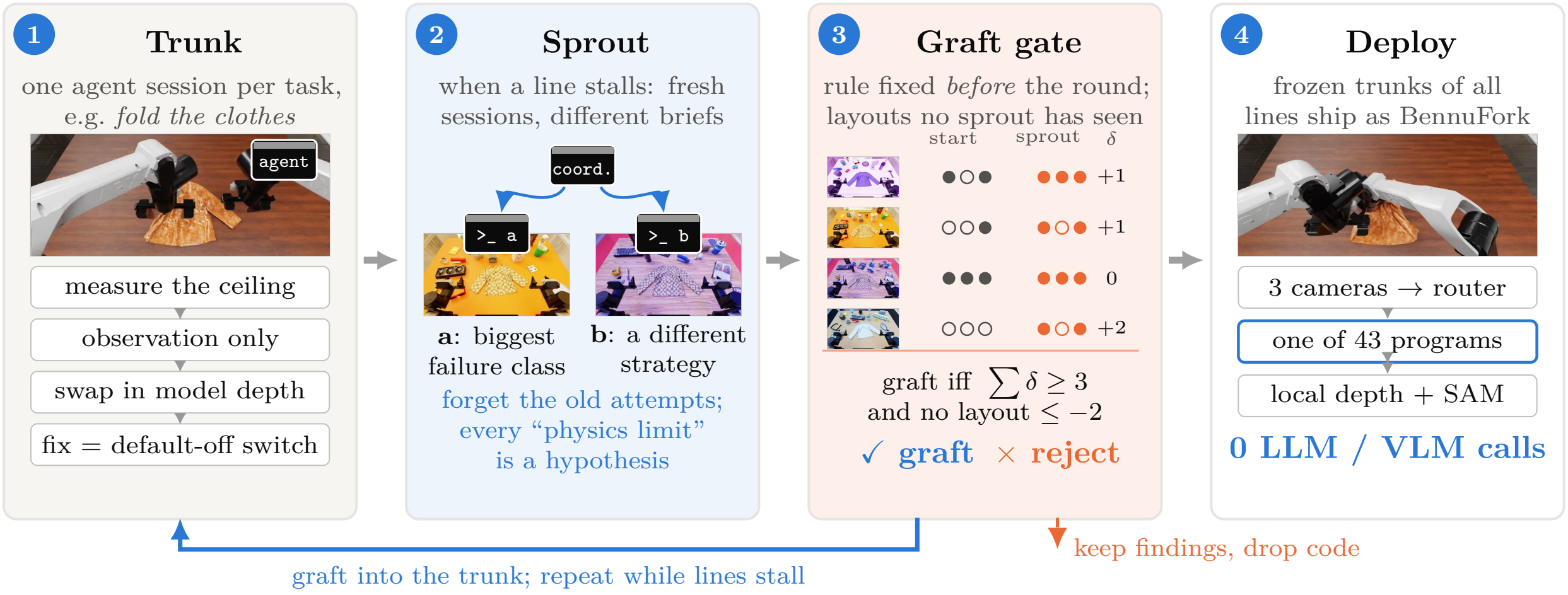}}
\caption{\textbf{Sprout-and-Graft on a RoboDojo task (fold the clothes).} \textcircled{\scriptsize 1} A trunk session owns the task line and takes it from the success check to a frozen, observation-only controller; every fix is isolated behind a default-off feature switch. \textcircled{\scriptsize 2} When the line stalls, the coordinator starts fresh sessions on copies of the frozen code, each on its own simulator; sprout $a$ attacks the biggest failure class, sprout $b$ tries a different strategy, and both treat the trunk's verdicts as hypotheses. \textcircled{\scriptsize 3} Each frozen candidate runs against the baseline configuration on reserved layouts (example layouts shown; per-layout counts are illustrative), three times each; it is grafted only if the paired gain $\sum \delta$ is at least 3 and no layout loses 2 or more (the real round-6 result for this task: 29/30 vs.\ 24/30, $+5$, worst layout $0$). \textcircled{\scriptsize 4} The frozen trunks ship as \method{}, which calls no LLM or VLM.}
\label{fig:method}
\end{figure}

\paragraph{Sprout-and-Graft.}
We propose \textbf{\sg{}}, a protocol that combines both ingredients: divergent exploration by fresh agents and convergent selection by a test fixed in advance (\cref{fig:method}).
Forking an agent into a fresh context is not new~\citep{cai2026forkflush}; what we add is (i) a brief that explicitly challenges the incumbent agent's verdicts, and (ii) a referee sealed before any result exists.
Together, they turn development-time compute into reliable progress: more forks per stalled task, each on its own simulator, filtered by a gate that decides which changes survive.
Every task development line is owned by a long-running \textbf{trunk}: one coding-agent session that takes the task from its benchmark success check to a frozen, observation-only controller.
When a trunk stalls, a coordinator \textbf{sprouts} fresh agent sessions from the trunk's frozen code---typically two per task with deliberately different briefs---giving each its own code copy, compute budget, and instruction to treat the trunk's conclusions as hypotheses.
Each sprout ends by freezing a single candidate configuration, which is \textbf{grafted} back into the trunk only if, on reserved layouts it never saw, it (i) beats the trunk under a rule written before the round began, and (ii) breaks no layout that used to work (\cref{sec:graft}).
Rejected sprouts contribute their diagnostic findings to subsequent rounds, while their code is discarded.

The protocol is deliberately conservative---and that conservatism is the point.
Across twelve rounds and 147 sprouts,  only 31 passed the graft gate: 56 were rejected, 35 stopped without proposing a candidate, and the remaining 25 comprised no-loss checks on ceiling tasks (13), candidates never evaluated (8), or merges by recorded human exceptions (4) (\cref{fig:sprouts}).
For example, one rejected sprout won six more episodes than the baseline code yet dropped a single layout from 3/3 to 1/3; the per-layout clause caught a change that helped some geometries only by breaking another.

\paragraph{The product: a policy that makes no LLM or VLM calls.}
Because all agent reasoning happens during sprouting and grafting,  development compute---147 sprouts and about 17{,}000 simulator batches over 18 days on up to 32 GPUs (\cref{fig:cluster})---distills entirely into ordinary executable code at deployment.
The resulting policy, \textbf{\method{}}, places the frozen trunks of all task lines as closed-loop programs behind a rule-based instruction router: reading only the official observation (three RGB cameras, robot state, and language instruction), it makes \textbf{zero LLM or VLM calls} in any episode while relying on a shared multi-view metric depth model co-trained across task lines  by collecting frames of their own failure cases.
In a self-test on the public seed-2 layouts under the official protocol, \method{} reaches a score of 86.4 and a success rate of 81.0\%, surpassing the best official entry (74.2 / 68.9\%)---though we note this is not an official hidden-seed evaluation and seed 2 is not strictly held out (\cref{sec:exp-protocol}).
Across the released skill library, 36.7\% of task-code functions  share an identical implementation with another package, concentrated within related manipulation families (\cref{sec:reuse}).
Beyond benchmark simulation, the same agentic loop transfers to physical hardware: on a physical dual-arm robot, agents iterate controllers in a simulator rebuilt from a single demonstration of the real scene~\citep{sun2026reset}, and real-world failures flow back as new simulator conditions (\cref{sec:real2sim}).

\paragraph{Contributions.}
\begin{enumerate}
  \item \textbf{Development-time scaling by agent forks}: \sg{}, a protocol that spends compute at development time on parallel agent forks and breaks an agent's rut by sprouting fresh sessions with complementary briefs that treat the trunk's verdicts as hypotheses (\cref{sec:method}).
  \item \textbf{A referee fixed in advance}: pre-registered, paired, interleaved gates with a per-layout no-regression clause, motivated by measured render nondeterminism, large score swings from identical code, and episode-position effects (\cref{sec:noise}), and validated over twelve rounds and 147 sprouts (\cref{sec:exp-sg}).
  \item \textbf{\method{}}, an inference-time policy with no LLM or VLM calls  covering all 54 RoboDojo task variants, paired with an RGB-only multi-view metric depth model trained jointly across the task lines (\cref{sec:policy,sec:depth}).
  \item \textbf{Real2Sim2Real}: transferring the same agentic development loop to a physical dual-arm robot through simulators rebuilt from real demonstrations and real failures fed back into simulation (\cref{sec:real2sim,sec:exp-real}).
\end{enumerate}

\section{Related Work}
\label{sec:related}

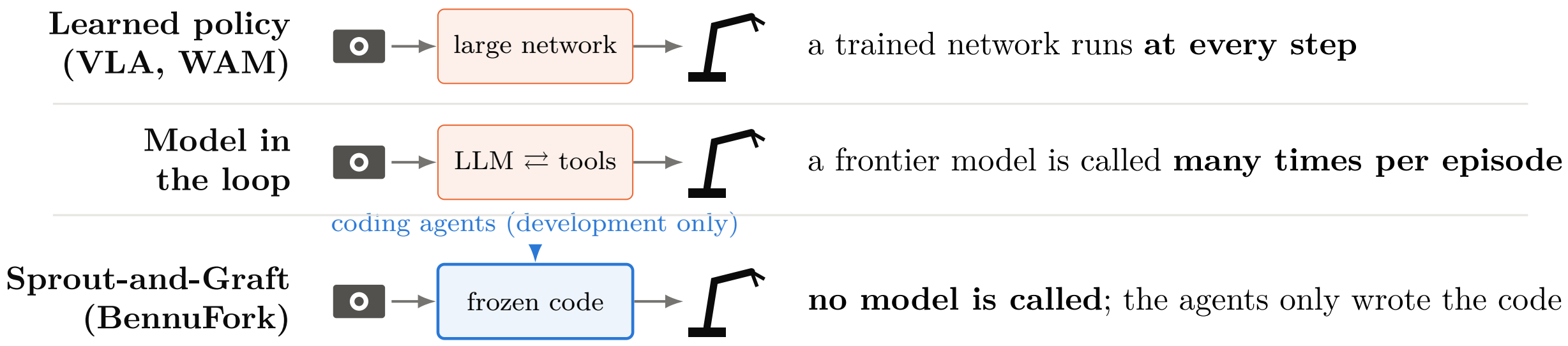
\begin{figure}[!htbp]
\centering
\resizebox{\textwidth}{!}{
\begin{tikzpicture}[
  font=\footnotesize, >={Latex[length=2mm]},
  box/.style={draw=bfink2!50, rounded corners=2pt, fill=bfpaper, align=center, inner sep=3pt, minimum height=8mm, minimum width=2.1cm, font=\scriptsize},
  hot/.style={box, fill=bforangebg, draw=bforange},
  cool/.style={box, fill=bfbluebg, draw=bfblue},
  arr/.style={->, draw=bfink2!80, line width=0.8pt},
  row/.style={font=\small\bfseries, text=bfink, anchor=east, align=right},
  verdict/.style={font=\small, anchor=west, align=left}]

\newcommand{\robo}[2]{\begin{scope}[shift={(#1,#2)}]
  \fill[bfink] (-0.2,-0.38) rectangle (0.2,-0.28);
  \draw[line width=2.2pt, bfink, line cap=round] (0,-0.28) -- (0.08,0.22) -- (0.48,0.32);
  \draw[line width=1.1pt, bfink] (0.48,0.32) -- (0.54,0.16); \draw[line width=1.1pt, bfink] (0.48,0.32) -- (0.62,0.24);\end{scope}}
\newcommand{\cam}[2]{\begin{scope}[shift={(#1,#2)}]
  \draw[fill=bfink2, rounded corners=1pt, draw=none] (-0.28,-0.18) rectangle (0.28,0.18);
  \draw[fill=white, draw=none] (0,0) circle (0.1); \fill[bfink2] (0,0) circle (0.05);\end{scope}}

\node[row] at (-0.2,0) {Learned policy\\(VLA, WAM)};
\cam{0.4}{0}
\node[hot] (n1) at (2.3,0) {large network};
\robo{4.15}{0}
\draw[arr] (0.75,0) -- (n1); \draw[arr] (n1) -- (3.9,0);
\node[verdict] at (5.1,0) {a trained network runs \textbf{at every step}};

\node[row] at (-0.2,-1.25) {Model in\\the loop};
\cam{0.4}{-1.25}
\node[hot] (n2) at (2.3,-1.25) {LLM $\rightleftarrows$ tools};
\robo{4.15}{-1.25}
\draw[arr] (0.75,-1.25) -- (n2); \draw[arr] (n2) -- (3.9,-1.25);
\node[verdict] at (5.1,-1.25) {a frontier model is called \textbf{many times per episode}};

\node[row] at (-0.2,-2.75) {\sg{}\\(\method{})};
\node[font=\scriptsize, text=bfblue, anchor=south] (dev) at (2.3,-2.2) {coding agents (development only)};
\cam{0.4}{-2.75}
\node[cool, line width=0.9pt] (n3) at (2.3,-2.75) {frozen code};
\robo{4.15}{-2.75}
\draw[arr] (0.75,-2.75) -- (n3); \draw[arr] (n3) -- (3.9,-2.75);
\draw[->, bfblue, line width=0.8pt, dashed] (dev.south) -- (n3.north);
\node[verdict] at (5.1,-2.75) {\textbf{no model is called}; the agents only wrote the code};

\draw[bfgrid, line width=0.6pt] (-2.9,-0.62) -- (13.0,-0.62);
\draw[bfgrid, line width=0.6pt] (-2.9,-1.82) -- (13.0,-1.82);
\end{tikzpicture}}
\caption{\textbf{Where the model sits at run time.} A learned policy runs a large network at every step; a model-in-the-loop agent calls a frontier model many times per episode; with \sg{}, coding agents work only during development, and the robot runs the frozen code they leave behind.}
\label{fig:paradigms}
\end{figure}

\paragraph{Learned generalist policies.}
Vision-language-action models and world-action models map observations to actions with trained weights.
On RoboDojo the strongest learned entries include GO-3 Nano Preview, WorldScape~\citep{su2026worldscape} and VPP2~\citep{guo2026vpp2}, which transfers video-prediction priors to action generation.
\method{} trains no policy; its only learned component is a perception model.

\paragraph{Model-in-the-loop agents.}
RoboDawn exposes discrete motion commands to a VLM acting in closed loop~\citep{guo2026robodawn}.
PyRUA-Lean lets GPT-6 Astra compose primitives into Python cells that check and retry locally, reducing tokens while raising success~\citep{si2026pyrua}.
URAI and HexaShell divide the work between a programming agent that writes tools and an execution agent that calls them; HexaShell's optimizer rewrites tools after each failure and its tools triangulate positions across views~\citep{ge2026urai,gao2026hexashell}.
In all of these a model decides at test time (\cref{fig:paradigms}, middle).

\paragraph{Self-improving agents.}
Letting agents improve their own controllers (run, read the failure, change the code, run again) is recursive self-improvement (RSI) in its simplest physical form.
EmbodiedEvo distills physical feedback into Skills and Lessons on one playground scene per task and freezes them for test~\citep{li2026embodiedevo}.
PhysicalRSI lets a System-2 model rewrite its own System-1 harness and selects among candidate harnesses by embodied performance~\citep{physicalrsi2026}; PhysEvo adds a meta-agent that revises tools and its own diagnostics~\citep{tian2026physevo}; RoboDoctor keeps linked experience records~\citep{yu2026robodoctor}; RoboHarn-Evo evolves hierarchical physical knowledge~\citep{bao2026roboharn}; RAX scales online exploration and compiles agents into code~\citep{huang2026rax}; RESET reconstructs a verified simulation world from one demonstration to self-improve skills across embodiments~\citep{sun2026reset}; and a recent survey positions RSI within robot learning~\citep{sun2026reskill,luo2026rsi}.
Closest to our gate, Recursia promotes changes to a shared executable stack through paired selection and regression checks~\citep{chen2026recursia}.
Outside robotics, a supervisor that restructures teams of coding agents escapes local optima in kernel optimization~\citep{cao2026eat}.
\sg{} differs in where it puts the rigor: the unit of exploration is an \emph{independent agent session} with its own copy of the code, and the unit of acceptance is a \emph{pre-registered} paired test on layouts the explorer never saw, with a per-layout clause and interleaving that our noise measurements showed to be necessary.

\paragraph{Escaping idea basins.}
In autoresearch agents, independent runs plateau in different ``idea basins''; periodically forking an agent into parallel trajectories with fresh chat contexts and continuing from the best scorer escapes them~\citep{cai2026forkflush}.
We share the observation that a single agent stays in one region of solution space, and we do not claim the parallel, fresh-context exploration itself as new.
The setting differs: that work selects by the highest score on an evaluation the agents can observe, while a robot simulator is noisy enough that the highest score is often luck (\cref{sec:noise}).
\sg{} therefore adds the two pieces named in \cref{sec:intro}, a selection rule fixed before any result exists (paired, interleaved, per-layout) and briefs that target the trunk's own verdicts, together with default-off switches so that several accepted changes compose, coordination across dozens of task lines, and a deployed policy with no model at test time.

\paragraph{Code as policy.}
Code-only policies with no model at test time have been argued for as an ``embodied Turing machine'' view of control~\citep{hu2026coap}.
\method{} is an instance of this stance under RoboDojo's official, depth-free configuration.

\paragraph{Benchmark and tooling.}
We evaluate through the XPolicyLab policy standard~\citep{xpolicylab2026} on RoboDojo~\citep{chen2026robodojo}.

\section{Sprout-and-Graft}
\label{sec:method}

\sg{} has two halves: divergent exploration by fresh agents that are told to doubt the trunk, and convergent selection by a referee the explorers cannot influence. The referee has to be fixed before any result exists, because in a robot simulator two runs of identical code can differ by tens of points (\cref{sec:noise}), so ``it scored higher is not evidence on its own.

Throughout, we use three kinds of layouts. \emph{Development} layouts are the ones a trunk or sprout uses to build and debug. \emph{Reserved} layouts are used only by the graft gate, and no sprout sees them. \emph{Held-out} layouts are used only to report final results, and never enter development or a gate.

All controllers were written and revised by coding-agent sessions, each in its own terminal with file-system and shell access to a shared cluster.
People set goals, approved the few decisions that the agents escalated (for example, opening a reserved layout set or merging against a gate), and stopped lines; they did not write controller code for the lines described here.

\subsection{The trunk}
\label{sec:trunk}
Each task, or a base task together with its randomized variant, is owned by one long-running session.
The trunk takes its line through six phases (\cref{fig:method}, panel 1):
(1) read the task's success check and partial-score rules in the benchmark code and run a do-nothing episode;
(2) build a \emph{reference} controller that reads simulator state, to learn whether the robot can do the task at all; this arm is never submitted, and when its ceiling is too low the line stops early;
(3) replace every state read by perception from the official observation, with an asset gate that rejects any batch whose runtime touches undeclared files;
(4) replace simulator depth by the shared depth model (\cref{sec:depth}), the only submittable configuration;
(5) repair failures one at a time, each repair behind a new default-off switch that must win a paired A/B against the current configuration;
(6) freeze: snapshot the code with a checksum manifest and the depth-weight hash, and write a hand-off with results, known limits and rejected switches.
A stop rule, written in advance, ends a line that keeps missing its target.

\begin{figure}[tbp]
\centering
\resizebox{\textwidth}{!}{\input{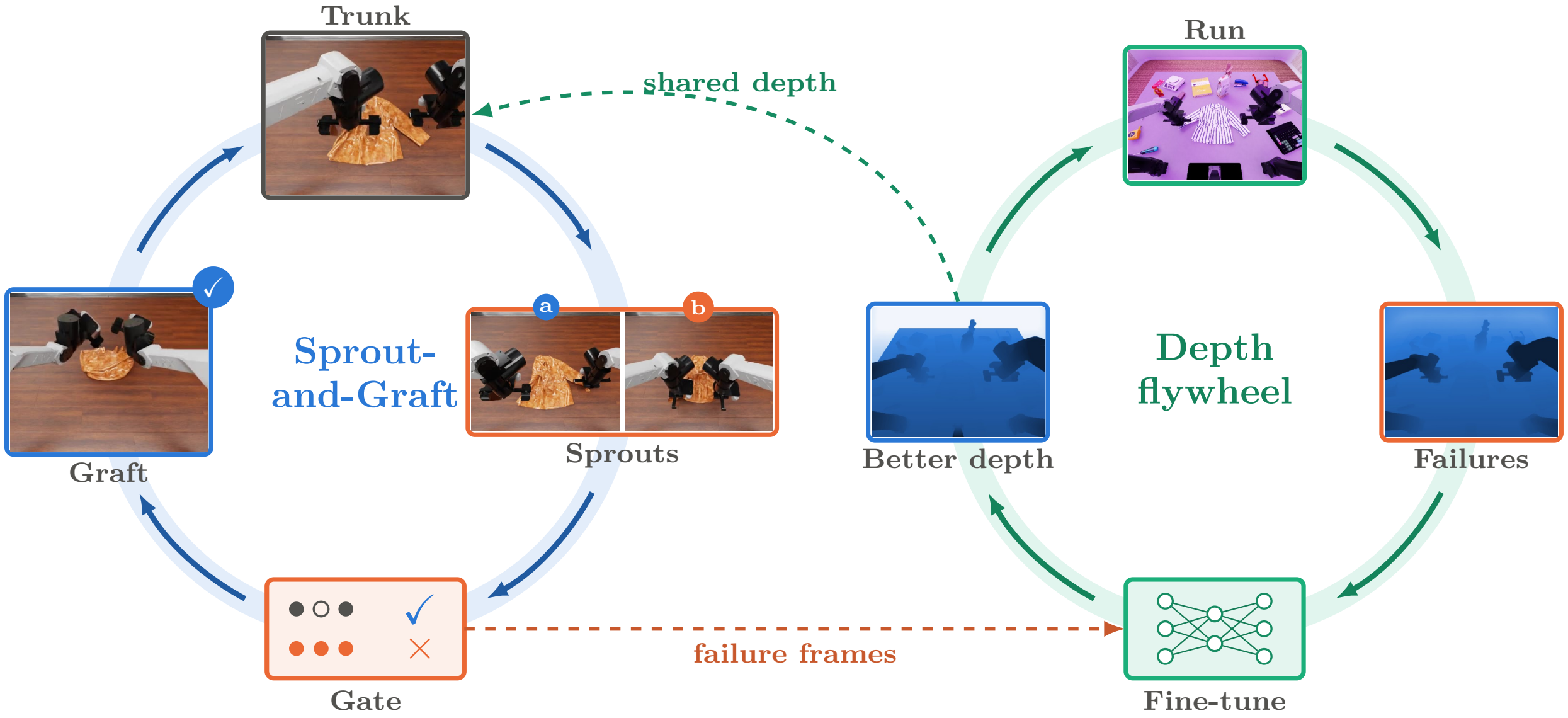}}
\caption{\textbf{Two flywheels.} Left: fresh sprouts $a$, $b$ rework the frozen trunk, and only candidates that pass the paired gate are grafted. Right: the shared depth model is fine-tuned on frames of the task lines' own failures, and the improved depth model feeds back into every trunk.}
\label{fig:round}
\end{figure}

\subsection{Sprouting}
\label{sec:sprout}
When a line stalls, the coordinator opens a \emph{round} for it (\cref{fig:round,fig:method}, panel 2).
It copies the trunk's frozen package into one or two fresh directories, records their hashes, and starts a new agent session in each with a brief (\cref{app:brief}).
In later rounds the two sprouts of a task get different assignments: sprout $a$ attacks the largest remaining failure class, and sprout $b$ tries a different strategy; they are told not to coordinate.
Each sprout explores for a fixed time box (3--6 hours) on layouts that are not reserved.
Its brief makes three things explicit.
The trunk's verdicts (``closed'', ``physics limit'', ``infeasible'') are hypotheses to be re-tested.
Every new behavior goes behind its own default-off switch, so the start configuration remains byte-identical to the trunk.
And ``nothing beats start'' is an acceptable result.
A sprout ends by freezing one candidate: the exact switch string of both arms, paired per-layout results with hosts and end steps, failure classes before and after, and what it dropped and why.

\subsection{Grafting}
\label{sec:graft}
Before a round starts, the coordinator writes down, for each task, a set of \emph{reserved} layouts that no sprout may run, the number of repeats, and the adoption rule.
After the sprouts freeze, it runs the start and candidate arms on those layouts (\cref{fig:method}, panel 3), interleaved in the same time window, in the same batch order, alternating which arm goes first, and scores them by script from the episode logs.
For a task $t$ with reserved layouts $R_t$ and $s_\ell(\cdot)$ the successes on layout $\ell$ over the repeats, the candidate $c$ is grafted over the start $c_0$ if
\begin{equation}
\Delta = \sum_{\ell\in R_t} \bigl[s_\ell(c) - s_\ell(c_0)\bigr] \;\ge\; 3
\qquad\text{and}\qquad
\min_{\ell\in R_t} \bigl[s_\ell(c) - s_\ell(c_0)\bigr] \;>\; -2 .
\label{eq:gate}
\end{equation}
The second clause is what distinguishes a robust change from a trade: a candidate that wins on most layouts by breaking one is rejected.
Grafted candidates are then confirmed once more on held-out layouts before they enter the submitted package, with a slightly lower margin ($\Delta \ge 2$) because those layouts were not chosen to contain the target failure.
Earlier rounds used other pre-registered rules suited to their data (Wilcoxon signed-rank tests over per-layout means, exact McNemar tests over paired episodes); the rule for a round never changed after its results were seen.

\begin{algorithm}[t]
\caption{One Sprout-and-Graft round (coordinator view)}
\label{alg:sg}
\begin{algorithmic}[1]
\Require frozen trunk $c_0$ for each stalled task $t$
\State write reserved layouts $R_t$, repeats $k$ and the gate (\cref{eq:gate}) to a file \textbf{before} any sprout starts
\For{each stalled task $t$ \textbf{in parallel}}
  \State sprout $a$, $b$ $\gets$ new agent sessions on copies of $c_0$ \Comment{briefs differ; no coordination}
  \State each sprout explores on layouts $\notin R_t$, then freezes one candidate $c$ with all switches explicit
\EndFor
\For{each frozen candidate $c$}
  \State run $c_0$ and $c$ on $R_t$, $k=3$ repeats, interleaved, same order, alternating first arm
  \If{\cref{eq:gate} holds} \State graft $c$ into the trunk; confirm on held-out layouts
  \Else \State keep the sprout's findings; drop its code
  \EndIf
\EndFor
\end{algorithmic}
\end{algorithm}

\subsection{Coordination and infrastructure}
\label{sec:infra}
A coordinator session patrols the cluster every 15 minutes: it checks that the scheduler is alive, looks at batches per host and queues per line, nudges idle lines, re-checks the statistics behind each line's claims, promotes a lesson found by one line into a shared brief read by all, and escalates to a person only decisions that change what is allowed.
A single scheduler serves three to four hosts with eight GPUs each, two job slots per GPU; idle GPUs are lent to other lines and sibling sprouts rotate fairly.
Lines enqueue batches of at most three layouts; the scheduler records a code fingerprint in every run, runs the asset gate before each launch, and rejects any job on a sealed seed unless it carries a coordinator confirmation tag.
A batch can be stopped only through the process IDs it recorded at launch, after a pattern-based kill once terminated an unrelated line's batch.
\Cref{fig:cluster} shows every batch the scheduler launched.

\subsection{Rules, each traced to an incident}
\label{sec:rules}
The protocol accumulated rules as the agents, or we, drew wrong conclusions.
\Cref{tab:rules} lists the main ones next to the incident that introduced each; the full list is in \cref{app:rules}.

\begin{table}[tbp]
\centering
\caption{Rules of \sg{} and the incident that introduced each (selection; full list in \cref{app:rules}).}
\label{tab:rules}
\small\rowband
\begin{tabularx}{\textwidth}{>{\raggedright\arraybackslash}p{0.33\textwidth}X}
\toprule
\textbf{Rule} & \textbf{Incident} \\
\midrule
Repeat each layout; compare per layout & identical code on the same layouts: batch means 10 / 43 / 100 / 10 \\
Same window, interleaved, same batch order & a stored baseline scored 3/4; the same code run alongside the candidate scored 0/4; a layout passed as episode 1 and failed as episode 2 \\
Spell out every switch in both arms & one arm relied on a default, both arms ran identical code, and the result was reported as ``no regression'' \\
Confirm the switch fired & several switches never triggered, so their A/Bs measured nothing \\
Accept by score, not by argument & a genuine bug fix in coin depositing scored 74.3 against 84.3 \\
No interim totals; no extra rounds after looking & insert key read 0.12 on a partial layout set and 0.25 when complete \\
Reserved and held-out sets, used once & layouts that had entered the depth training set were found in a ``clean'' set \\
Constants only from observable quantities & two lines tried to fit constants against simulator truth \\
\bottomrule
\end{tabularx}
\end{table}

\section{The Product: \method{}}
\label{sec:policy}

\method{} is what remains when every trunk is frozen.
It follows the XPolicyLab standard~\citep{xpolicylab2026} with \texttt{env\_cfg=arx\_x5} and end-effector actions.

\paragraph{Inputs and constraints.}
At every step the policy receives the instruction, three RGB images (head and two wrists) and the robot state (joint angles, end-effector poses, the echo of the gripper command).
The configuration provides no depth image and no camera matrices.
\texttt{task\_name}, \texttt{seed} and every other benchmark identifier are removed from the configuration before the agent sees it.
The policy reads no simulator state and no object asset; during development every observation-only batch passed the runtime file-access gate.

\paragraph{Router.}
At the first observation the router matches the normalized instruction against the instruction patterns of 43 registered capabilities and keeps the selected program until reset.
For the one activity where two programs share an instruction under different scene conditions, pushing the T block on a clean table versus a re-textured table with distractors, it adds a fixed image test on the head view (fraction of plain-table pixels and edge density).
Every other randomized variant runs the same program as its base task.
The router is 75 lines of Python without a learned component.

\begin{figure}[tbp]
\centering
\begin{minipage}[c]{0.6\textwidth}
\includegraphics[width=\linewidth]{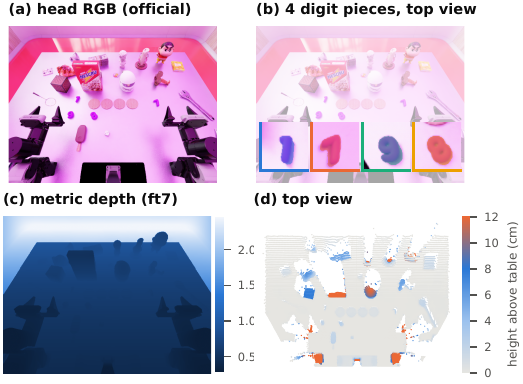}
\end{minipage}\hfill
\begin{minipage}[c]{0.37\textwidth}
\captionof{figure}{\textbf{Perception without an LLM or VLM}, from one seed-2 episode of the released package. (a) Official head image; (b) the four digit pieces, segmented as thin objects 1--3.5\,cm above the table in model depth and rectified to a metric top view, where their silhouettes are matched against rendered digit templates; (c) metric depth from our model on RGB and end-effector poses alone; (d) the table region back-projected with the recomputed camera, colored by height above the table.}
\label{fig:perception}
\end{minipage}
\end{figure}

\paragraph{Program library.}
Each capability is a closed-loop program that runs in its own process with a pinned interpreter; the release contains 38 program packages.
Although they were written for different activities by different sessions, the programs converged to a common structure:
\begin{enumerate}
  \item an explicit, object-centric \emph{task state} measured from the images (positions, orientations, which slot is filled, which step of a sequence is done), latched where it cannot change (e.g., the table plane) and re-measured where it can;
  \item \emph{staged control}: approach, align, act and retreat stages whose geometric targets come from that state;
  \item \emph{checks with bounded retries} after each stage (did the grasp close on the object, did the object move, is the arm itself in the view), and a fixed fallback when a check keeps failing;
  \item \emph{named switches} for every behavior added during development, each fixed to the value that won its own paired test.
\end{enumerate}

\paragraph{Perception stack.}
Three local models run on the policy GPU: our metric depth model (\cref{sec:depth}), SAM~2.1, and SAM~3 for text-prompted segmentation.
Camera intrinsics and extrinsics are recomputed from public constants of the robot description and the current end-effector poses; they match the simulator's matrices to within $5\times10^{-7}$.
3-D positions come from depth back-projection (\cref{fig:perception}), cross-checked by triangulation where two cameras see the object.
Peak GPU memory of the policy side is about 27\,GB per server.

\section{A Shared Asset: RGB-Only Metric Depth}
\label{sec:depth}

The leaderboard configuration provides neither depth nor camera matrices, yet most programs need metric 3-D positions at centimeter accuracy, and insertion tasks at millimeter accuracy.
Monocular foundation models fail here out of the box (\cref{tab:zeroshot}), consistent with the observation that off-the-shelf depth networks underperform triangulation on RoboDojo~\citep{gao2026hexashell}.
We therefore treated depth as an asset that all task lines improve together.

\paragraph{Model.}
We fine-tune the multi-view (any-view) branch of Depth Anything~3 Nested-Giant on simulated RGB-D frames.
The input is the three RGB images and their camera poses, computed from public camera constants and the current end-effector poses (\cref{sec:policy}).
Metric scale comes from aligning the predicted camera centers to the three known camera positions (a Sim(3) fit), so no table calibration is needed.
The output has the simulator's depth format, so a program developed on simulator depth runs unchanged on model depth.
A three-view frame takes 170--190\,ms in bf16 on one GPU.

\paragraph{Lines recollect their own failures.}
The training set grew over six versions (ft2--ft7).
Besides exploration frames from all 54 variants, each task line recollected frames of its own failure cases and submitted them: hand-held bottles, thin rods, close-ups of keyholes, sockets and coin slots, basket handles, plates and neighboring objects.
ft7 trains on 120{,}713 items with region-weighted losses (concave interiors $\times2$, bottom rims $\times1.5$, edges $\times2.5$) at $644\times476$, on seed-0 layouts and seed-1 layouts 0--7 only.
A version replaces its predecessor on a task only if the paired object-error difference is not worse at 90\% confidence; a version that regresses on a task is not forced on that task's line.
This is the graft gate again, applied to a shared model rather than to a program.

\begin{table}[tbp]
\centering
\caption{Zero-shot depth models on 750 head frames from the task lines (median absolute error in mm; ``raw'' is the model's own metric output, ``object'' is after a per-frame affine fit to ground truth, which favors the models). The fine-tuned model needs no fit: on the 38 of these frames with predictions from both models, per-frame median error falls from 21.2\,mm (zero-shot DA3 Nested-Giant, raw) to 3.7\,mm, and the released ft7 reaches 1.42\,mm (head) on unseen seed-1 layouts.}
\label{tab:zeroshot}
\small\rowband
\begin{tabular}{lrrrr}
\toprule
Model & raw & affine-fit & affine-fit, object & ms / frame \\
\midrule
DA3 Nested-Giant (3 posed views) & 67.6 & 9.1 & 26.2 & 188 \\
DA3 Large (3 posed views) & 68.9 & 19.2 & 41.5 & 131 \\
VGGT-Omega (3 views, up to scale) & 149.0 & 10.5 & 42.1 & 164 \\
DA3 Metric-Large (per view) & 156.6 & 17.9 & 38.2 & 158 \\
MoGe-2 ViT-L (per view) & 446.9 & 10.8 & 38.9 & 198 \\
\bottomrule
\end{tabular}

\end{table}

\begin{figure}[tbp]
\centering
\includegraphics[width=\textwidth]{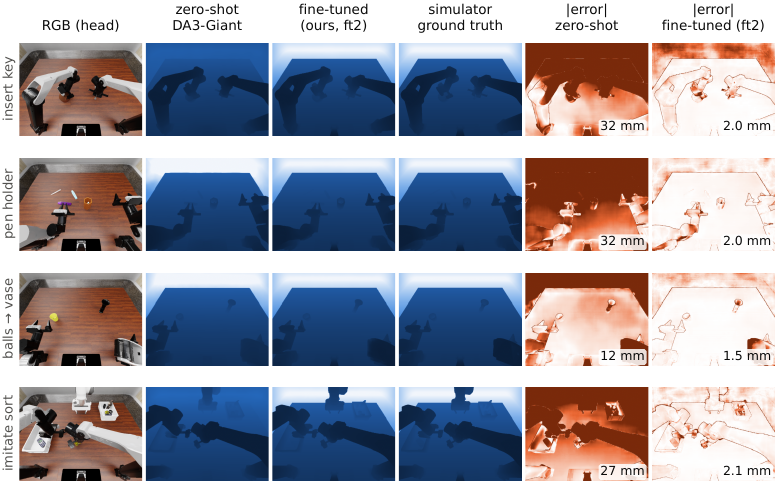}
\caption{\textbf{Zero-shot vs.\ fine-tuned depth} on the same head frames (columns 2--4 share a color scale per row; error maps clipped at 30\,mm). Numbers are the per-frame median absolute error. Whereas the zero-shot model is off by 12--32\,mm, the fine-tuned model is within about 2\,mm except at object boundaries and the far wall.}
\label{fig:depthqual}
\end{figure}

\begin{figure}[tbp]
\centering
\begin{minipage}[c]{0.5\textwidth}
\includegraphics[width=\linewidth]{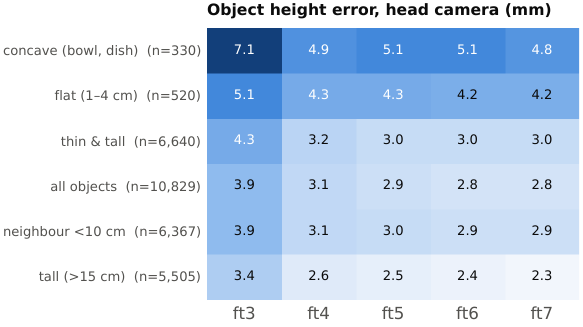}
\end{minipage}\hfill
\begin{minipage}[c]{0.46\textwidth}
\captionof{figure}{\textbf{Where the error goes across versions.} Median absolute error of object height from the head camera, by object class, on the same seed-1 objects for every version. Thin and tall objects and push-T blocks improved most from ft3 to ft7, whereas concave objects (bowls, dishes) and flat objects remain the hardest.}
\label{fig:depthversions}
\end{minipage}
\end{figure}

\paragraph{Where depth still limits success.}
Average error hides the failures that matter.
To separate the effect of depth from that of the rendered image (the leaderboard renderer differs slightly from the one that produces simulator depth), we ran the same program with ft7 on the official images, with ft7 on the images rendered alongside simulator depth, and with simulator depth itself.
On picking from a conveyor by image this gave 9/35 and 6/35 for the first two; on key insertion 2/20, 5/20 and 12/20.
The rendered image is not the cause; the gap is depth itself.
On the conveyor task, ft7 measures flat distractors as taller in single frames, so the program commits to the wrong object; on key insertion the millimeter tolerance is below what the model reliably delivers.
Neither multi-frame fusion nor changing when the program commits closed the gap, and both lines froze with the limit documented.

\section{Real2Sim2Real: Taking the Loop to a Real Robot}
\label{sec:real2sim}
\begin{figure}[t]
\centering
\resizebox{\textwidth}{!}{\input{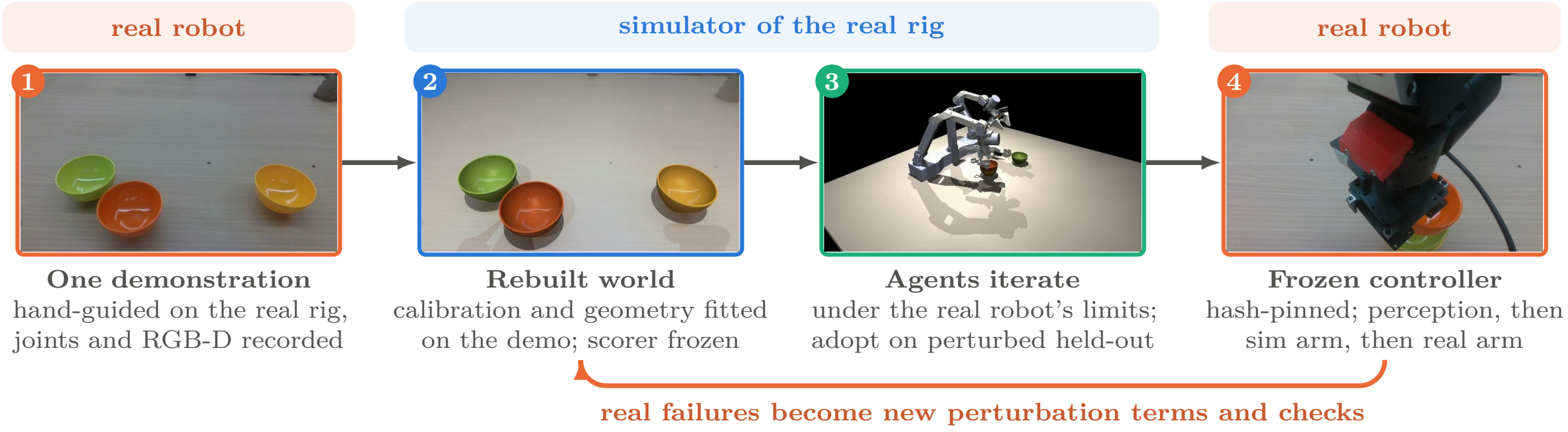}}
\caption{\textbf{Real2Sim2Real.} \textcircled{\scriptsize 1} One hand-guided demonstration on the real rig. \textcircled{\scriptsize 2} The rebuilt simulation world, rendered over the demonstration image to verify that it matches. \textcircled{\scriptsize 3} A coding agent iterates the controller in that world under the real robot's limits and is adopted only on perturbed held-out layouts. \textcircled{\scriptsize 4} The frozen controller runs on the real arms, while real-world failures flow back as new simulator conditions.}
\label{fig:r2s}
\end{figure}

\begin{figure}[t]
\centering
\setlength{\tabcolsep}{1pt}\renewcommand{\arraystretch}{0.5}
\begin{tabular}{@{}c@{\hspace{3pt}}ccc@{}}
 & {\scriptsize\textbf{simulation (rebuilt world)}} & {\scriptsize\textbf{real robot: start}} & {\scriptsize\textbf{real robot: end}} \\[2pt]
\rotatebox{90}{\parbox{0.134\textwidth}{\centering\scriptsize\textbf{stack\\bowls}}} & \includegraphics[width=0.318\textwidth]{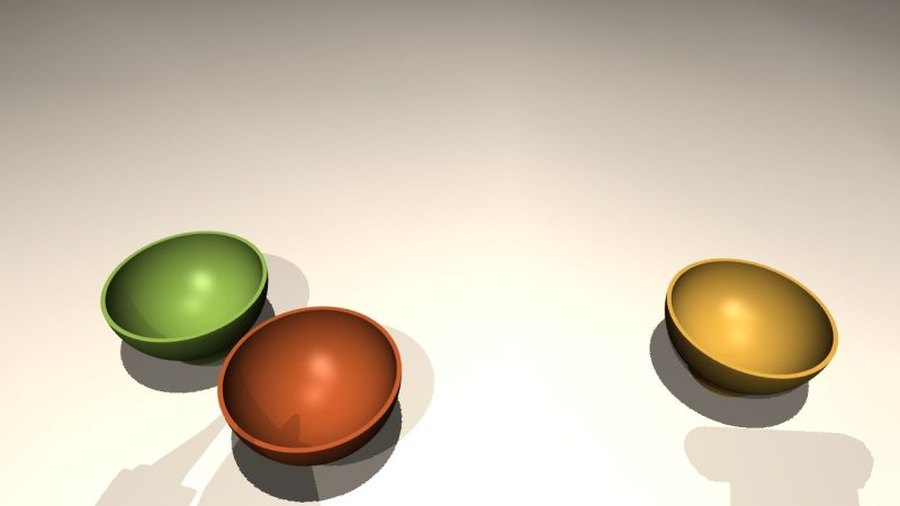} & \includegraphics[width=0.318\textwidth]{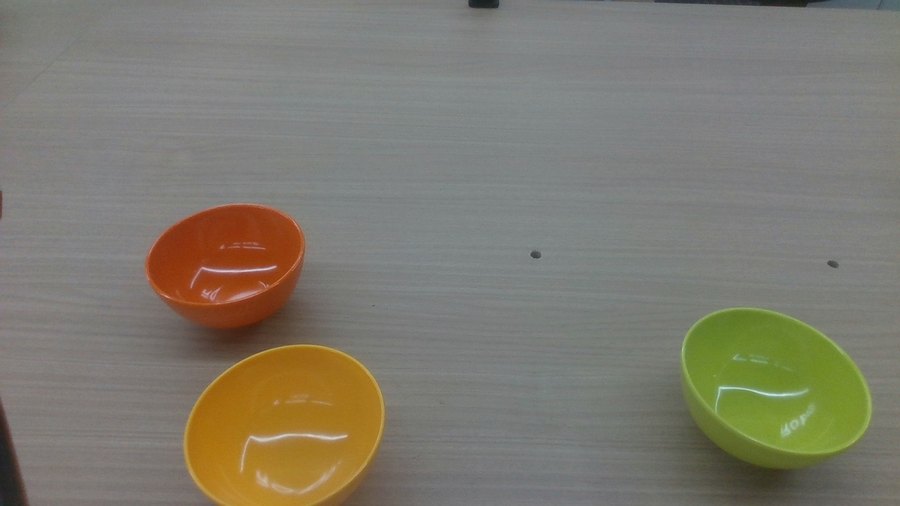} & \includegraphics[width=0.318\textwidth]{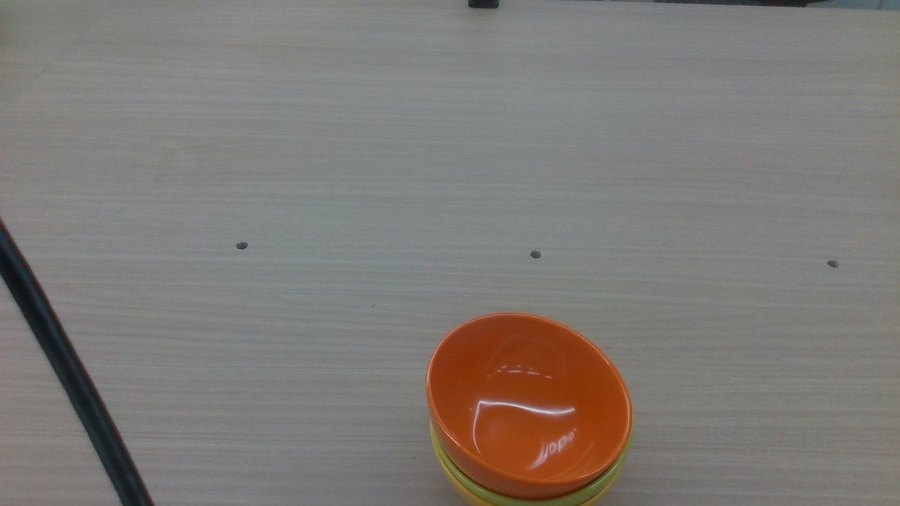} \\[1pt]
\rotatebox{90}{\parbox{0.134\textwidth}{\centering\scriptsize\textbf{insert\\tube}}} & \includegraphics[width=0.318\textwidth]{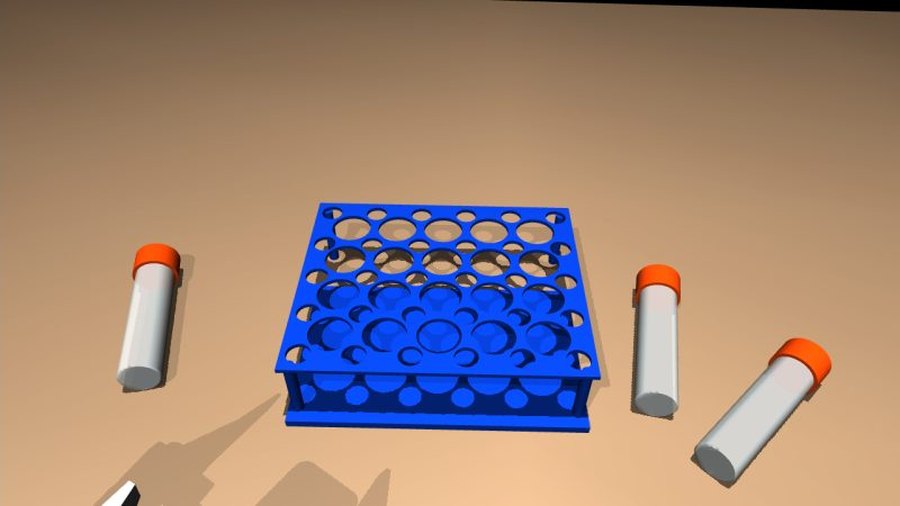} & \includegraphics[width=0.318\textwidth]{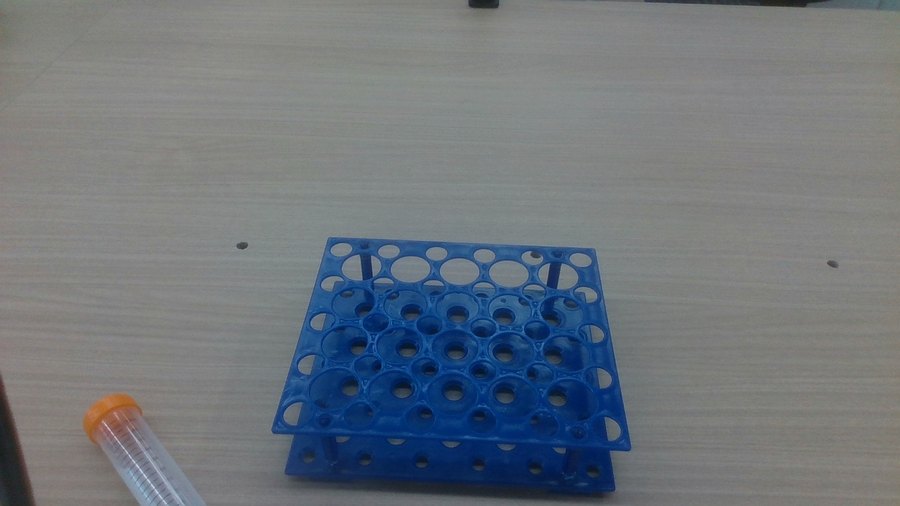} & \includegraphics[width=0.318\textwidth]{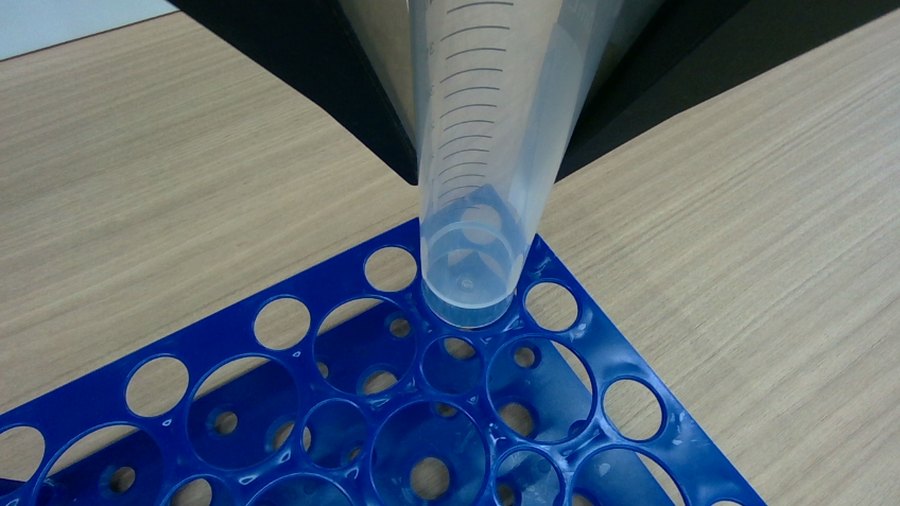} \\[1pt]
\rotatebox{90}{\parbox{0.134\textwidth}{\centering\scriptsize\textbf{classify\\objects}}} & \includegraphics[width=0.318\textwidth]{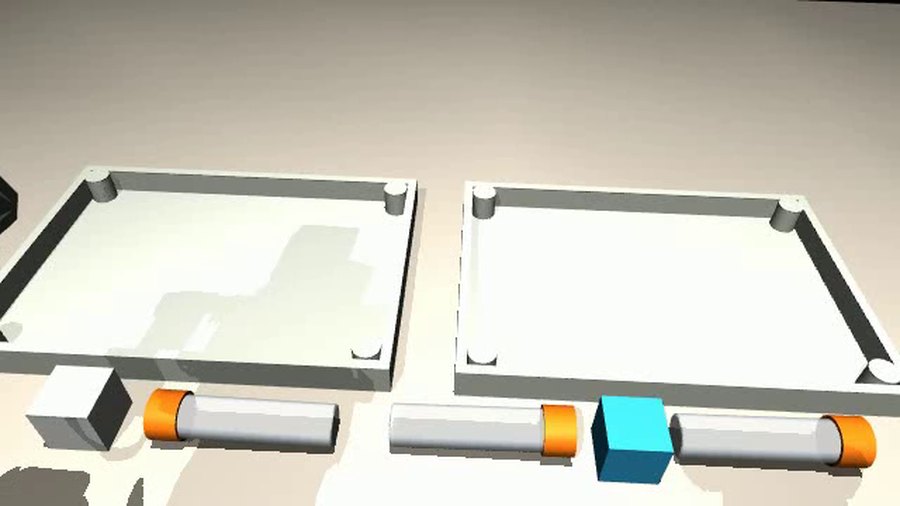} & \includegraphics[width=0.318\textwidth]{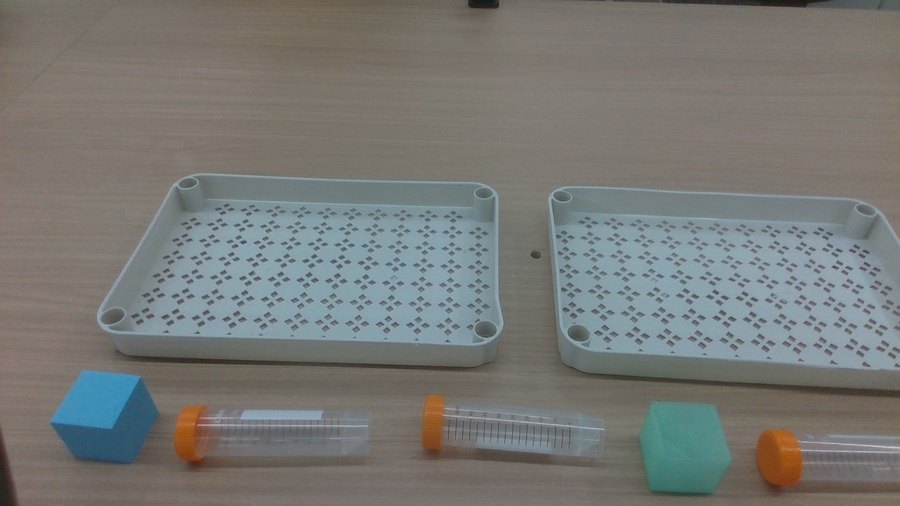} & \includegraphics[width=0.318\textwidth]{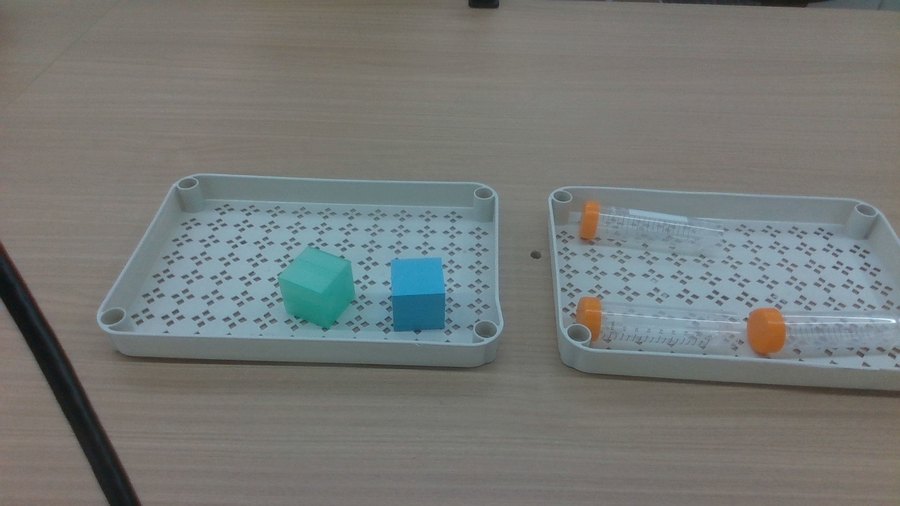} \\[1pt]
\end{tabular}

\caption{\textbf{Real2Sim2Real on a physical dual-arm robot.} Each row shows the simulation world rebuilt from the real scene, followed by the first and last head-camera frames of one real episode with the frozen controller. For the tube task, the last frame comes from the wrist camera and shows the tube entering the rack hole.}
\label{fig:real}
\end{figure}

The same loop runs on a physical robot.
We rebuilt eleven RoboDojo tasks on our own dual-arm rig, an ARX AC-one upper body with two X5 arms, a head D435i and two wrist D405 cameras, and let coding agents iterate their controllers in a simulator of that rig rather than of the benchmark.
The cycle has four steps (\cref{fig:r2s}); \cref{fig:real} shows three of the rebuilt tasks in simulation and on the real robot.

\paragraph{Real to sim.}
A task world is built from one hand-guided demonstration, or, where none exists, from the RoboDojo task and the measured sizes of the real objects.
Calibration is fitted on the demonstration itself: aligning the head depth with the rendered robot at the recorded joints reduced the head-camera residual from 15.1 to 1.8\,mm.
Object geometry comes from the demonstration's RGB-D rather than a ruler, and the task scorer is frozen before any practice run.

\paragraph{Iterate within the real robot's limits.}
The simulator enforces the real joint limits, a 0.35\,rad/s speed limit, the fingertip safety box and the table floor; an episode that violates any of them scores zero.
As in \sg{}, one agent session owns each task, and a version is adopted only on held-out layouts under perturbation, which covers what remains after the fitted calibration (head pose $1^\circ$/8\,mm, gripper opening $\pm5$\,mm, object size $\pm3\%$, table height $\pm4$\,mm).

\paragraph{Sim to real.}
The frozen controller ships as a hash-pinned package and starts in three stages: perception only, then the simulated arms driven by the live cameras, and finally the real arms with an operator at the power switch.
A shared safety layer stops any command outside the limits.

\paragraph{Real back to sim.}
A real failure changes the simulator, not the robot-side code.
A systematic grasp offset of about 1\,cm in object sorting added depth-scale, per-object and arm-frame errors to the perturbation set; colour thresholds that found no tube caps under real lighting were replaced by text-prompted segmentation; and pauses of 50--85\,s for planning led to an inverse-kinematics solver about $12\times$ faster that leaves every planning decision unchanged.

\section{Experiments}
\label{sec:exp}
We first ask whether \sg{} works (\cref{sec:exp-sg}), then how much of the resulting code is shared across tasks (\cref{sec:reuse}), how controllers carry over to a real robot (\cref{sec:exp-real}), and finally how the released policy compares with the official leaderboard (\cref{sec:exp-main}).

\subsection{Protocol}
\label{sec:exp-protocol}
RoboDojo scores each task by a success check and a progress score; the leaderboard averages tasks within each of five capability groups (a randomized variant is merged with its base task) and then averages the groups.
Official numbers come from a hidden seed with 50 layouts per task.
Development used the public layouts of seeds 0 and 1, so reporting those would overstate performance.
We instead report a self-test on the public seed-2 layouts with the official protocol: the first 50 layouts of every standalone task and the first 25 standard plus 25 randomized layouts of every generalization task, 2{,}100 episodes, one episode per layout, aggregated with the official summary script.
All runs use the released package through the official evaluation entry point with \texttt{arx\_x5}, end-effector actions and ft7 depth, with no API credentials in the environment; a smoke test with credentials deliberately set recorded zero API calls and zero outbound connections.
Seed 2 is not strictly held out: in the last rounds before release, a few candidates were adopted after paired runs on seed-2 layouts, so the self-test may be slightly optimistic for those tasks; the hidden official seed was never available to us.
This is one of the three seeds; per-task numbers carry about $\pm10$ points of noise (\cref{sec:noise}), and the group and overall averages are the meaningful quantities.

\subsection{Does Sprout-and-Graft work?}
\label{sec:exp-sg}

\paragraph{Why the referee is fixed in advance.}
\label{sec:noise}

Sprouting produces many candidate ideas; the harder part is telling which of them are real. This paragraph quantifies how easily a robot simulator fools that judgement, and why every gate of \sg{} is fixed before results exist.
Every number in this section comes from runs whose code, overrides, layout list, layout order and GPU host were identical.

\begin{figure}[tbp]
\centering
\includegraphics[width=\textwidth]{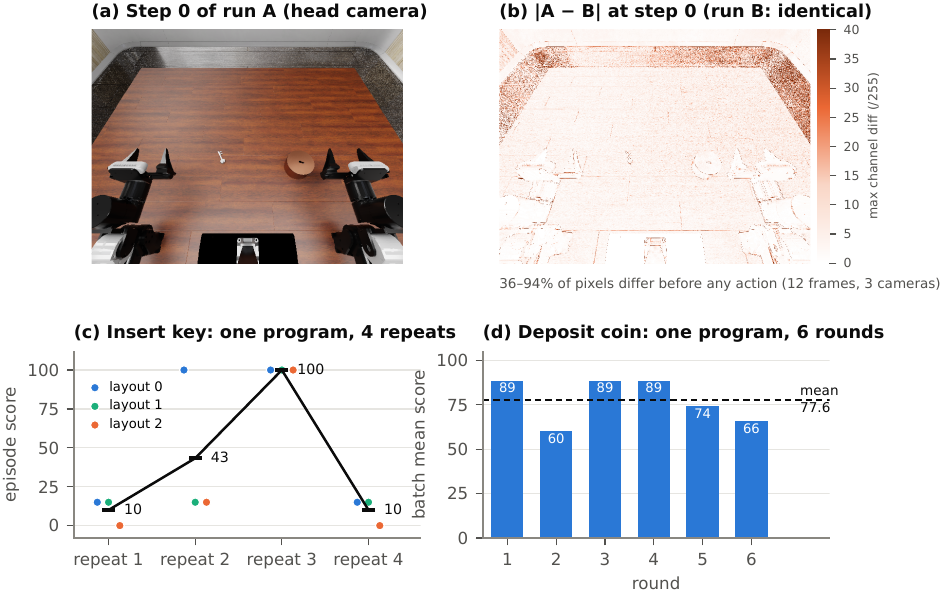}
\caption{\textbf{Identical inputs, different outcomes.} (a, b) Two runs with identical code, overrides, layouts, order, and device: their saved frames differ before the first action in 36--94\% of pixels across 12 frames from three cameras (mean absolute difference 0.31--3.94 per channel); most differences are sparse speckle on reflective surfaces, but some layouts differ inside the workspace. (c) One insertion program on the same three layouts, four repeats: batch means 10, 43, 100, and 10. (d) One coin-depositing program on the same seed-1 layouts, six rounds: 60.0 to 88.6.}
\label{fig:noise}
\end{figure}

\paragraph{Rendering is not deterministic.}
\Cref{fig:noise}a,b compares the step-0 head image of two such runs.
The difference is small in magnitude but nearly everywhere: between 36\% and 94\% of pixels change across the twelve frames we compared.
Propagated through perception, it moves estimated slot centroids by 0.03--0.93\,mm and key axes by 0.12--0.43$^\circ$.
That alone cannot flip an episode, but contact physics and decisions that sit near a threshold amplify it.
The depth model is not the source: two calls on the same inputs agree bit for bit.

\paragraph{Outcomes swing by tens of points.}
Running one insertion program four times on the same three layouts gave batch means of 10, 43, 100 and 10 (\cref{fig:noise}c); a layout that ``always fails'' in two runs can succeed one time in four.
A coin-depositing program over six rounds spanned 60.0--88.6 (\cref{fig:noise}d), and three identical model-depth runs of a key-insertion version on four layouts scored 78.8, 36.2 and 57.5: one layout failed every time, one succeeded every time, and the other two were coin flips.
Separating a 25\% layout from a 0\% layout needs about ten runs.

\paragraph{Order inside a batch matters.}
In one conveyor task, a layout passed as the first episode of a batch and failed as the second and third, with identical initial poses and code: rendered frames drift across episodes within one simulator session, and the grasp closed eight steps later.
A comparison is therefore only fair if both arms run the same layouts in the same order.

\paragraph{Stored baselines mislead.}
A baseline measured earlier the same day scored a layout 3/4; the same code, run alongside the candidate, scored it 0/4.
Comparing a candidate against a stored baseline can manufacture a large effect in either direction.

\begin{finding}
Under this noise, single-run and two-run comparisons cannot accept or reject a change, and a comparison against a baseline from another time window or another batch order is not a comparison. Every one of these facts became a rule of \sg{} (\cref{tab:rules}).
\end{finding}

\begin{figure}[tbp]
\centering
\includegraphics[width=\textwidth]{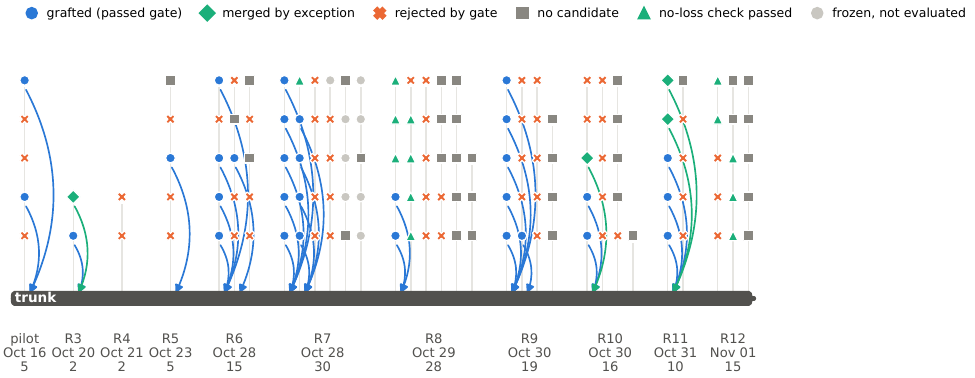}
\caption{\textbf{Every sprout, by round and verdict.} Each stem is one sprout session started from the trunk; arrows mark grafts. Of 147 sprouts over twelve rounds, 31 were grafted by their gate, 13 passed only a no-loss check on a ceiling task, 56 were rejected, 4 were merged by a recorded human exception, 35 froze at the baseline code without a candidate and 8 froze a candidate that never entered a final evaluation.}
\label{fig:sprouts}
\end{figure}

\paragraph{Twelve rounds, 147 sprouts.}
\Cref{fig:sprouts} shows every sprout.
The pilot round forked two task lines three and two ways; rounds 3--5 sprouted one or two tasks at a time; round 6 sprouted seven tasks in parallel with two sprouts each; rounds 7 and 8 sprouted about thirty each; rounds 9--12 narrowed to the tasks that were still low and ran 10 to 20 sprouts each, with round 12 adding the sweep, mug-hanging and laptop lines.
The gate is strict: over the twelve rounds it grafted about one sprout in five (\cref{tab:sprouts}), and the yield fell as the easy failure classes were used up: in rounds 11 and 12, fixes that gained up to $+7$ episodes on development layouts tied on reserved layouts (insert key: 20 vs.\ 20, then 9 vs.\ 10), because the classes they repair rarely occur there. Round 12 therefore used a sign-test gate fixed in advance (wins minus losses at least $\max(3,\lceil 0.15n\rceil)$ and one-sided $p\le0.10$), and adopted nothing.
Rejections were not wasted: every rejected sprout's result file records what it tried and why it failed, and several later sprouts started from those findings.

\begin{table}[tbp]
\centering
\caption{\textbf{What each round tried and what the gate decided} (selection; every sprout is in \cref{fig:sprouts}).}
\label{tab:sprouts}
\small\rowband
\begin{tabularx}{\textwidth}{l l >{\raggedright\arraybackslash}X l}
\toprule
Round & Task & Sprout's hypothesis $\rightarrow$ evidence & Verdict \\
\midrule
pilot & pour liquid & the bottle spins in the gripper during the pour $\rightarrow$ 79/100 vs.\ 64/100 paired, McNemar $p{=}0.014$ & grafted \\
pilot & pour liquid & the pouring lip sits 0.9\,cm off $\rightarrow$ lip moved, 50/80 vs.\ 60\% & rejected \\
pilot & organize table & parallel handling and an alarm low band $\rightarrow$ 16 pairs, $p{=}0.008$, $+14.8$ & grafted \\
3 & match \& pick (conveyor) & pinch the camera's lens cylinder $\rightarrow$ camera class 12/14 vs.\ 2/14; regression 12/14 vs.\ 12/14 & grafted \\
3 & insert tubes & straighten the elbow in the upright swing $\rightarrow$ $+14.5$ but $p{=}0.075$ & exception \\
4 & pick from conveyor (image) & a chroma-histogram matcher $\rightarrow$ 55/72 vs.\ 52/72, $p{\approx}0.52$ & rejected \\
5 & deposit coin & fix a real threshold bug $\rightarrow$ 74.3 vs.\ 84.3 over 4 paired rounds & rejected \\
6 & deposit coin ($a$) & the ``contact physics'' failures were empty first pinches from an off-centre pinch point; re-centre it $\rightarrow$ 22/24 vs.\ 15/24, worst layout 0 & grafted \\
6 & push T, random ($a$) & reach limit per arm, looser stop tolerance, skip a 45-step park $\rightarrow$ 13/20 vs.\ 7/20, worst layout 0 & grafted \\
6 & fold clothes, random ($a$) & reject impossible cloth masks; back out after the hem release $\rightarrow$ 29/30 vs.\ 24/30, worst layout 0 & grafted \\
6 & pour balls ($b$) & approach yaw that avoids the wrist singularity $\rightarrow$ 23/30 vs.\ 20/30, worst layout $-1$ & grafted \\
6 & insert key ($b$) & accept a stereo keyhole face only within 4\,mm of the observed face $\rightarrow$ 13/30 vs.\ 7/30 \emph{but one layout 3/3 $\rightarrow$ 1/3} & \textbf{rejected} \\
6 & insert tubes ($a$, $b$) & relay for all-on-one-side layouts $\rightarrow$ only 1 of 10 reserved layouts had that case & rejected \\
7 & charger ($a$) & five find-class switches, one assuming a fixed charger height $\rightarrow$ 26/27 vs.\ 18/27, worst layout 0 & grafted \\
7 & xylophone ($a$, $b$) & start already 26/27 $\rightarrow$ 24/27 and 25/27 on the no-loss check & rejected \\
9 & pick from conveyor (image) ($a$) & shape mode, flat yaw, velocity guard $\rightarrow$ 15/18 vs.\ 8/18, worst layout 0 & grafted \\
10 & insert key ($b$) & teeth and bow from RGB $\rightarrow$ 12/27 vs.\ 8/27 \emph{but one layout 0/3 vs.\ 2/3} & \textbf{rejected} \\
10 & push T, random ($b$) & pad-ring prior and a re-look $\rightarrow$ 25/27 vs.\ 23/27 (+2, short of the +3 bar), worst layout 0 & exception \\
11 & coin ($a$, $b$) & re-look before the pinch $\rightarrow$ 42/45 vs.\ 37/45, but layout L41 0/3 vs.\ 3/3 in both arms & exception \\
11 & insert key ($a$) & +7 on development layouts $\rightarrow$ 20/45 vs.\ 20/45 on reserved layouts & rejected \\
12 & insert key ($a$) & +7 on the panel again $\rightarrow$ 9/15 vs.\ 10/15, sign test $p=0.875$ & rejected \\
\bottomrule
\end{tabularx}
\end{table}

\begin{figure}[tbp]
\centering
\begin{minipage}[c]{0.62\textwidth}
\includegraphics[width=\linewidth]{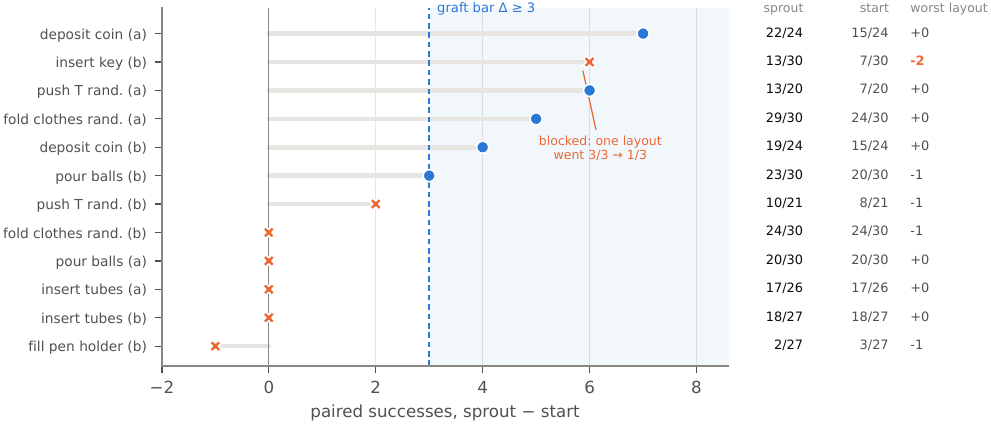}
\end{minipage}\hfill
\begin{minipage}[c]{0.35\textwidth}
\captionof{figure}{\textbf{The round-6 gate.} Twelve frozen sprouts on their task's reserved layouts ($\times3$, interleaved). Five cleared $\Delta\ge3$ with no layout losing two; the insert-key sprout cleared the margin but was blocked by the per-layout clause. Counts are paired successes.}
\label{fig:gate6}
\end{minipage}
\end{figure}

\paragraph{Stories from the lines.}
Four lines, one per panel of \cref{fig:teaser}, show what the twelve rounds looked like from inside.
\emph{Deposit coin: an old verdict overturned (panels 1 and 2).}
The same program scored between 60.0 and 88.6 over six rounds, and the trunk had classified 82 of 88 failures as ``place / sub-millimeter contact physics'', a limit nobody could fix.
A round-6 sprout, told that the trunk's verdicts were hypotheses, re-read the trunk's logs and 100 new truth-logged episodes and found that the first pinch was often empty or knocked the coin flat because the pinch point was 3--9\,mm off-centre along the rim; re-centring raised the first-pinch hold rate from 27/40 to 29/31.
\emph{Deposit coin, the other way (panel 3).}
In round 5 a sprout fixed a genuine threshold bug, and the fixed version scored 74.3 against 84.3 over four paired rounds; much of that gap is probably noise, since the base itself spanned 60--100, but the rule written in advance was to merge only if the change does not lose points, so we did not merge it.
\emph{Insert key: looking good, but not (panel 3).}
In round 6 a sprout won six more episodes than its start arm yet dropped one layout from 3/3 to 1/3 and was rejected (\cref{fig:gate6}); in rounds 11 and 12 two sprouts gained $+7$ episodes on development layouts, and on reserved layouts the gain was gone (20 vs.\ 20, then 9 vs.\ 10), so the gate rejected both.
\emph{Fold clothes: grafted (panel 4).}
A round-6 sprout for the randomized variant rejected impossible cloth masks and backed out after the hem release; it won 29/30 against 24/30 with no layout losing, and became part of \method{}.

\paragraph{The per-layout clause.}
\Cref{fig:gate6} shows the round-6 decisions.
Five of twelve candidates passed.
The insert-key sprout won six more episodes than its start arm in total, but on one layout went from 3/3 to 1/3: it helped some key geometries by breaking another.
A margin-only rule would have grafted it.

\paragraph{The limit of reserved sets.}
Both insert-tubes sprouts targeted one failure, all three tubes lying on one side of the rack, that occurred in only one of the ten reserved layouts.
The gate therefore could not have grafted them even if the fix worked; we recorded this before the evaluation and did not change the rule.
Choosing reserved layouts that contain the target failure, without letting the sprout see them, is an open design problem.

\begin{figure}[tbp]
\centering
\includegraphics[width=\textwidth]{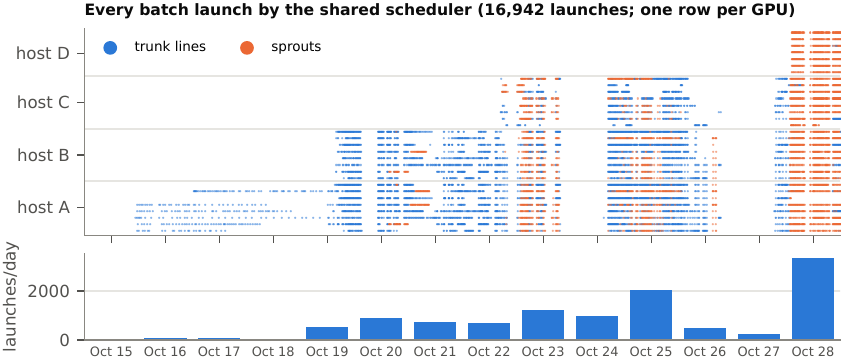}
\caption{\textbf{The cluster under Sprout-and-Graft.} Top: every batch launched by the shared scheduler, one row per GPU on up to four 8-GPU hosts (blue: trunk lines; orange: sprouts and their paired baselines). Bottom: launches per day. Sprout rounds appear as dense orange bands (Oct 23--25, Oct 28).}
\label{fig:cluster}
\end{figure}

\paragraph{Scale.}
From 15 October to the end of round 12 (1 November) the scheduler launched 16{,}942 batches (\cref{fig:cluster}), of which 10{,}484 belonged to sprouts or their reference arms.
The lines and sprouts recorded 16{,}899 distinct run directories.

\paragraph{More cases: three wrong diagnoses before the right one (sorting).}
On one sorting layout the program scored a mean of 13.8.
The trunk first found that a watch in the demonstration area was occluded and went undetected; fixing that did not move the score.
It then found that a ``standing phone'' in the image was in fact the gripper, smeared onto the table by the depth model; again no change.
The actual cause was that grasping the phone also lifted the adjacent watch.
A switch that checks that both jaws are clear before closing raised the layout to full score in all four repeats.

\paragraph{Color assumptions under randomization (push T).}
The randomized push-T variant started at 0\%: its color thresholds had been set on images from the simulator-depth renderer, whose colors differ from the official renderer's, and the re-textured tables broke them further.
Detecting the T block by its geometry raised clean seed-1 success to 27.5\%.
A round-6 sprout then found, offline over 486 trunk episodes, that slides from pinch points beyond 0.47\,m always crossed the midline and that a flat-pad area test triggered a 45-step park in every episode; capping reach, loosening the stop tolerance and skipping the park passed the gate with $+6$.

\paragraph{Retracting conclusions.}
Hand-offs must retract wrong conclusions in writing.
A charger-insertion failure first diagnosed as ``diagonal reach'' was the arm being unable to descend at that distance.
A custom inverse-kinematics solver's claimed 0.51\,m reach relied on joints winding through several turns, which is physically impossible; the real reach is 0.47--0.49\,m.
And an apparent slot-assignment error in tool storing was a 90$^\circ$ error in the toolbox's estimated orientation.

\subsection{Skill reuse and generality across tasks}
\label{sec:reuse}
\begin{figure}[tbp]
\centering
\includegraphics[width=\textwidth]{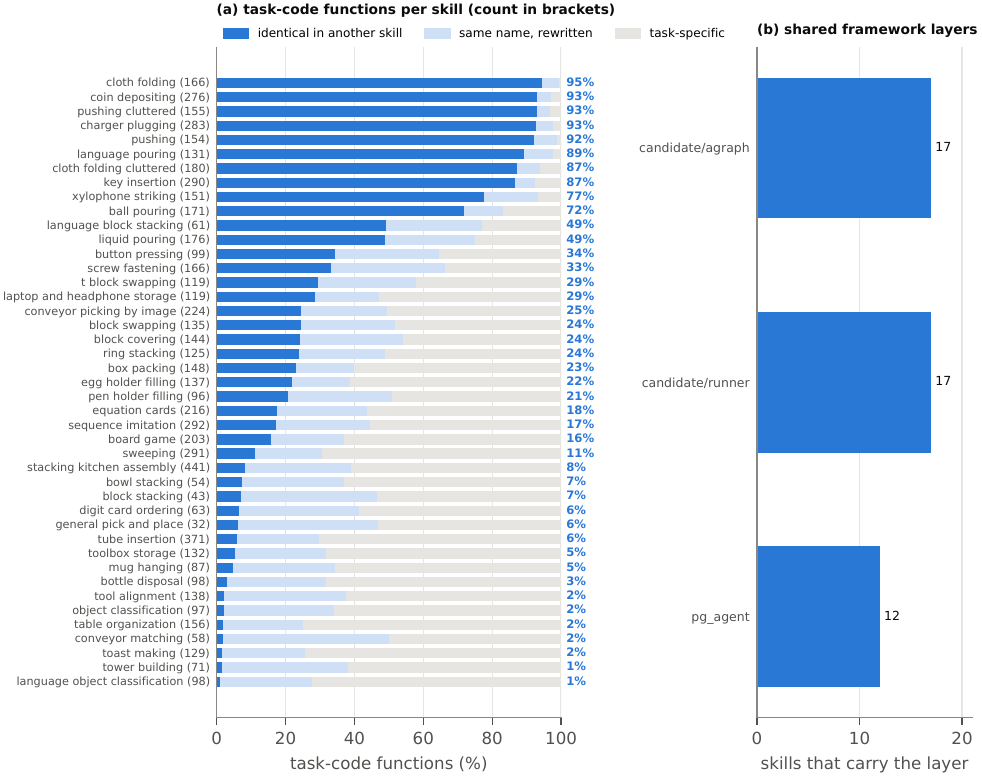}
\caption{\textbf{Function-level reuse across the released package.} (a) For each of 43 packages, the share of its task-code functions that are identical in another package, rewritten under the same name, or task-specific (function counts in brackets; sorted by identical share). (b) Number of packages carrying each shared framework module.}
\label{fig:reuse}
\end{figure}

The released package routes 54 task variants through 44 capabilities to 43 code packages.
To measure how much code is shared rather than rewritten, we parse every Python file of every package into abstract syntax trees and compare functions.
We separate two layers.
The \emph{framework layer} (the shared agent graph, runner and perception scaffolding, identified by path) holds 11{,}141 functions; its graph and runner modules ship in 17 packages and the perception modules in 12.
The \emph{task-code layer} holds the remaining 6{,}776 functions.
Each task-code function is classified against the task code of all other packages: \emph{identical} if another package contains a function with the same syntax tree, \emph{rewritten} if only the name matches, and \emph{task-specific} otherwise.
By this count 2{,}488 functions (36.7\%) are identical in another package, 1{,}424 (21.0\%) are rewritten and 2{,}864 (42.3\%) are task-specific (\cref{fig:reuse}).
Reuse is concentrated in families: ten packages, mostly lines that grew from one another (insertion, pushing, pouring, cloth folding), reuse more than 70\% of their task code, while packages written independently early on share mostly names.

By capability group (\cref{tab:reusegroups}), the generalization, precision, long-horizon and open-instruction packages draw 74--79\% of their functions from the shared framework layer or from code that is identical in another package, so a new task in these groups starts from most of its code already written. Memory packages were written independently on short programs and share 31\%. Package counts overlap: the stacking package serves both a generalization and a long-horizon task.

\begin{table}[tbp]
\centering
\caption{\textbf{Skill reuse by capability group.} Reused = framework layer plus task code identical in another package.}
\label{tab:reusegroups}
\small\rowband
\begin{tabular}{lrrrrrr}
\toprule
Group & Packages & Functions & Framework (\%) & Identical (\%) & Rewritten (\%) & Reused (\%) \\
\midrule
Generalization & 14 & 6{,}475 & 65.9 & 13.0 & 6.7 & \textbf{78.9} \\
Precision & 8 & 3{,}084 & 42.3 & 35.3 & 8.2 & \textbf{77.6} \\
Long-horizon & 8 & 4{,}529 & 70.1 & 3.4 & 7.9 & \textbf{73.6} \\
Open & 8 & 3{,}423 & 69.9 & 7.4 & 7.7 & \textbf{77.2} \\
Memory & 6 & 958 & 11.6 & 19.6 & 26.3 & \textbf{31.2} \\
\bottomrule
\end{tabular}

\end{table}

\subsection{Real-robot transfer}
\label{sec:exp-real}
We ran three of the rebuilt tasks end to end on the real robot with their frozen controllers: stacking three bowls, inserting one centrifuge tube into a rack (a simplified version of the tube task), and sorting blocks and tubes into two trays (\cref{fig:real}).
The other rebuilt tasks (filling a pen holder, hanging mugs, putting objects into a basket, packing a backpack, inserting a charger, storing objects in a safe, making bread, and packing and pouring fruit) have so far been evaluated only in simulation.
These are case-level demonstrations on our own objects, not a benchmark evaluation.

\subsection{Main results}
\label{sec:exp-main}
\Cref{tab:main} and \cref{fig:glance}a compare \method{} with the top entries of the official leaderboard.
The seed-2 self-test is 86.4 score and 81.0\% success, above the best official entry overall (74.2 / 68.9\% for Q0-Preview) and in four of the five groups; in memory it is level with Q0-Preview (93.6 vs.\ 93.7). The largest margins over the best entry in each group are on long-horizon (83.2 vs.\ 69.8, Q0-Preview) and precision (91.2 vs.\ 78.7, GO-3 Nano Preview) tasks.
Memory tasks reward exactly what code does well and models do poorly within an episode: storing a measured value, such as which cup hides the block or how many presses were shown, and acting on it many steps later.
Generalization is our weakest group (75.9), and within it the randomized variants: re-textured tables and up to 20 distractors break color and shape assumptions that each program learned on clean scenes.

\begin{table}[tbp]
\centering
\caption{Comparison with the top entries of the official RoboDojo leaderboard (score per capability group; Gen.\ is the mean of the standard and randomized variants; retrieved 2026-11-03). $^\dagger$Our row is a self-test on the public seed-2 layouts with the official protocol (\cref{sec:exp-protocol}), not an official evaluation. Every other method in the table runs a large model at test time; \method{} does not.}
\label{tab:main}
\small
\begin{tabular}{lccccc|cc}
\toprule
Method & Gen. & Prec. & Long-hor. & Memory & Open & Score & SR (\%) \\
\midrule
Q0-Preview & 64.0 & 65.3 & 69.8 & 93.7 & 78.2 & 74.2 & 68.9 \\
GO-3 Nano Preview & 36.5 & 78.7 & 68.2 & 64.5 & 61.7 & 61.9 & 56.4 \\
PyRUA-Lean & 48.3 & 44.8 & 54.3 & 68.4 & 60.6 & 55.3 & 50.4 \\
HexaShell-Preview & 39.2 & 41.3 & 42.9 & 84.5 & 58.0 & 53.2 & 46.9 \\
WorldScape-R$^2$SI & 43.0 & 23.5 & 51.5 & 65.8 & 49.2 & 46.6 & 39.4 \\
EmbodiedEvo & 35.2 & 25.2 & 33.8 & 79.4 & 51.8 & 45.1 & 39.0 \\
WALL-OSS-1.0-lite & 46.7 & 38.2 & 49.9 & 57.4 & 20.8 & 42.6 & 35.0 \\
VPP2 & 36.4 & 43.0 & 56.3 & 56.0 & 4.6 & 39.3 & 32.3 \\
\midrule
\textbf{\method{} (ours)}$^\dagger$ & 75.9 & 91.2 & 83.2 & 93.6 & 87.9 & 86.4 & 81.0 \\
\bottomrule
\end{tabular}

\end{table}

\begin{figure}[tbp]
\centering
\includegraphics[width=\textwidth]{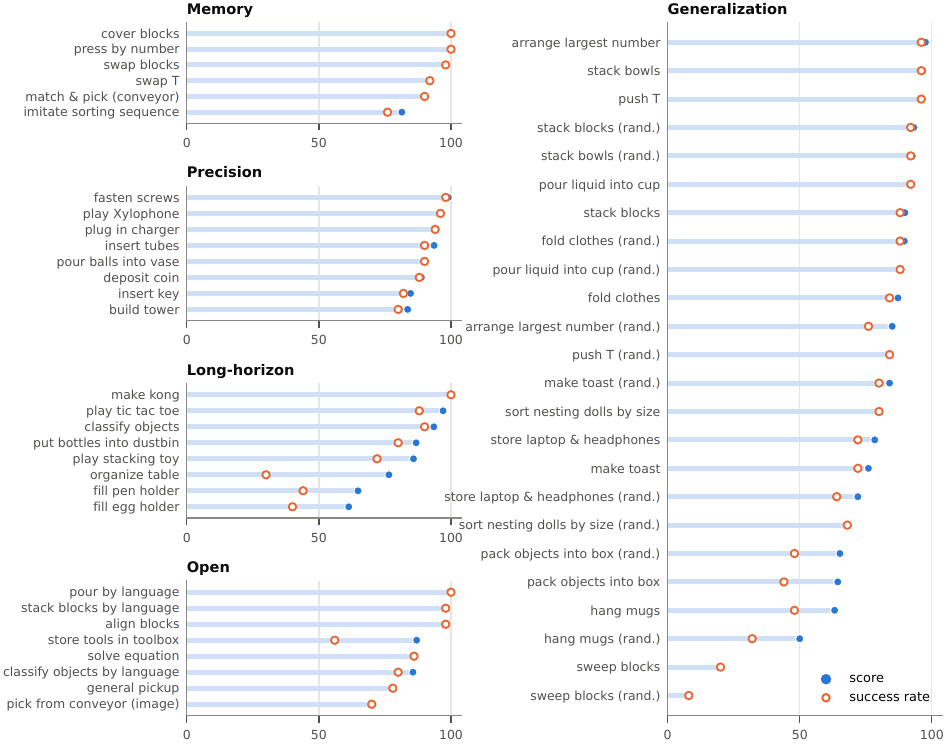}
\caption{\textbf{Seed-2 result for every task variant} (score: filled dot; success rate: hollow dot; dashed line: group mean). Self-test under the official protocol (\cref{sec:exp-protocol}); per-task numbers carry about $\pm10$ points of noise.}
\label{fig:tasks}
\end{figure}

\Cref{fig:tasks} breaks the estimate down by task variant.
Thirty-nine of the 54 variants score 80 or more, and one scores below 15\% success; we discuss the weak ones in \cref{sec:limits}.

\paragraph{Inference cost.}
\method{} makes no LLM or VLM call in any episode.
Its per-step cost is the program's own logic plus local perception when requested (170--190\,ms for depth on three views; segmentation on demand).
For comparison, PyRUA-Lean, a model-in-the-loop entry in the table, runs with a budget of 40 LLM calls per episode~\citep{si2026pyrua}.

\section{Limitations}
\label{sec:limits}
\method{} is a set of programs, one per activity: it generalizes across layouts and scene randomization of known activities, not to unseen activities.
Development used simulator state offline (reference controllers that measure a task's ceiling, truth logs for failure analysis, and the public demonstrations for a few tasks); none of these paths exists in the released policy, which reads only the official observation, and runtime constants had to come from observable quantities, a rule introduced partway through development.
The gate only sees failures that occur on its reserved layouts, so a correct fix for a rare failure can fail to pass (\cref{sec:exp-sg}).
Our self-test covers one of the three official seeds, a few late adoptions used its layouts, and per-task numbers carry roughly $\pm10$ points of noise.
Block sweeping remains the weakest task (20\% standard, 8\% randomized); for sweeping, even a reference controller with privileged state succeeded on only one of six layouts.
The real-robot results are qualitative: a few rebuilt tasks with our own objects on one rig, without a benchmark-scale evaluation.
Finally, removing the model from inference moves its cost to development: about 17{,}000 simulator batches over 18 days on up to 32 GPUs.

\section{Conclusion}
\label{sec:conclusion}
Coding agents can already write capable robot controllers. What they lack, in our experience, is a way out when they get stuck in a false diagnosis and a referee they cannot fool when they think they have escaped it.
\sg{} addresses both challenges by forking parallel agent sessions  from a frozen trunk and grafting back only candidates that clear a paired, interleaved, pre-registered test with a per-layout non-regression clause.
Most candidates did not survive---and the ones that did yielded \textbf{\method{}}, a robot policy that makes \textbf{no LLM or VLM calls} at inference.
The same agentic loop extends to a physical dual-arm robot through a simulator rebuilt from one demonstration, so far at the level of case demonstrations.
We plan to release the policy package,  depth weights,  self-improvement harness,  agent briefs, and full iteration logs.

\bibliographystyle{plainnat}
{\small\setlength{\bibsep}{2pt}
\bibliography{refs}}

\appendix
\section{Rules and the Incidents Behind Them}
\label{app:rules}

\begin{center}
\small\rowband
\begin{longtable}{p{0.4\textwidth}p{0.54\textwidth}}
\toprule
\textbf{Rule} & \textbf{Incident that introduced it} \\
\midrule
\endhead
$\ge 3$--4 repeats per layout; report confidence intervals & the same code, four repeats on the same layouts: batch means 10 / 43 / 100 / 10 \\
A/B arms in the same window, interleaved; no stored baselines & a baseline measured earlier scored 3/4; run alongside the candidate it scored 0/4 \\
Same batch composition and order in both arms & a layout passed as episode 1 of its batch and failed as episode 2 and 3 \\
Every switch written explicitly in both arms & one arm relied on a default; both arms ran identical code and were reported as ``no regression'' \\
Confirm the switch fired; deduplicate before counting & in sorting and pouring several switches never triggered, so their A/Bs measured nothing \\
Accept by score, not by argument & a genuine bug fix in coin depositing scored 74.3 against 84.3 \\
Removing a defect does not imply a gain & insert key: removing the first failure layer exposed the second \\
No interim totals & insert key: 0.12 on a partial layout set, 0.25 when complete \\
Number of rounds fixed in advance & guards against optional stopping \\
Arms balanced across hosts & a conveyor-memory layout failed 5/5 on one host \\
Reserved and held-out sets, run once at the end & layouts that had entered the depth training set were found in a ``clean'' set; the sets were moved to unseen layouts \\
Check for crashes before analyzing failures & half a day of ``official results'' were program crashes \\
Unit tests run on a clean copy of the code & tests depended on a log directory that happened to exist and was deleted on merge \\
Runtime constants only from observable quantities & two lines tried to calibrate constants against simulator truth \\
New switches default off; stop rules written in advance & avoids unbounded parameter tuning \\
Test the class the configuration actually selects & under model depth a subclass overrode the patched method, so a switch was dead code \\
Stop batches only by recorded process IDs & a pattern-based kill terminated an unrelated line's batch \\
Never serialize logs with a float fallback & a logging call crashed on an array and killed an episode during a final evaluation \\
Launch guards need an explicit final-evaluation bypass & a sprout's guard against reserved layouts rejected the coordinator's own final-evaluation jobs \\
\bottomrule
\end{longtable}
\end{center}

\section{Round-6 Final Evaluation}
\label{app:fork6}
\begin{table}[H]
\centering
\caption{Round-6 final evaluation on reserved layouts (paired successes, sprout vs.\ start, $\times3$ repeats). Graft iff $\Delta\ge3$ and worst layout $>-2$. Three further sprouts froze without a candidate (insert key $a$, pen holder $a$, conveyor by image $b$).}
\label{tab:fork6}
\small\rowband
\begin{tabular}{llccc l}
\toprule
Task & Sprout & Candidate & Start & $\Delta$ / worst layout & Verdict \\
\midrule
deposit coin & $a$ & 22/24 & 15/24 & $+7$ / $0$ & graft \\
deposit coin & $b$ & 19/24 & 15/24 & $+4$ / $0$ & graft \\
push T (randomized) & $a$ & 13/20 & 7/20 & $+6$ / $0$ & graft \\
push T (randomized) & $b$ & 10/21 & 8/21 & $+2$ / $-1$ & reject \\
fold clothes (randomized) & $a$ & 29/30 & 24/30 & $+5$ / $0$ & graft \\
fold clothes (randomized) & $b$ & 24/30 & 24/30 & $0$ / $-1$ & reject \\
pour balls into vase & $a$ & 20/30 & 20/30 & $0$ / $0$ & reject \\
pour balls into vase & $b$ & 23/30 & 20/30 & $+3$ / $-1$ & graft \\
insert key & $b$ & 13/30 & 7/30 & $+6$ / $\mathbf{-2}$ & \textbf{reject} \\
insert tubes & $a$ & 17/26 & 17/26 & $0$ / $0$ & reject \\
insert tubes & $b$ & 18/27 & 18/27 & $0$ / $0$ & reject \\
fill pen holder & $b$ & 2/27 & 3/27 & $-1$ / $-1$ & reject \\
\bottomrule
\end{tabular}
\end{table}

\section{Sprout Brief (excerpt)}
\label{app:brief}
Every sprout session starts from a shared brief and a task-specific start file. Excerpt of the round-7 brief:
\begin{rulebox}
\textbf{Treat the trunk's verdicts as hypotheses.} Words like ``closed'', ``limit'', ``physics'' and ``infeasible'' are not facts, and several of them were wrong last round. You may re-test any of them; argue with experiments.

\textbf{Switches.} All new behaviour goes behind a default-OFF switch. Write every switch explicitly in both arms of a comparison. Compare only against a start arm run in the same window, interleaved, on the same layouts. Historical baselines don't count.

\textbf{Narrow changes.} Prefer gating a change to the layouts it targets, so all other layouts run the start path byte-identically.

\textbf{Honest results.} If nothing beats start, freeze the start config and write down what you learned. That counts as a result.
\end{rulebox}

\section{Per-Task Seed-2 Results}
\label{app:tasks}
Self-test on the public seed-2 layouts with the official protocol (\cref{sec:exp-protocol}).
{\footnotesize\rowband\renewcommand{\arraystretch}{0.88}
\begin{longtable}{llcccc}
\toprule
Group & Task & SR (\%) & Score & SR rand. (\%) & Score rand. \\
\midrule
\endhead
Generalization & stack\_bowls & 96.0 & 96.6 & 92.0 & 92.6 \\
Generalization & push\_T & 96.0 & 96.0 & 84.0 & 84.0 \\
Generalization & pack\_objects\_into\_box & 44.0 & 64.4 & 48.0 & 65.2 \\
Generalization & fold\_clothes & 84.0 & 87.2 & 88.0 & 89.6 \\
Generalization & hang\_mugs & 48.0 & 63.2 & 32.0 & 50.0 \\
Generalization & sweep\_blocks & 20.0 & 20.0 & 8.0 & 8.0 \\
Generalization & pour\_liquid\_into\_cup & 92.0 & 92.0 & 88.0 & 88.0 \\
Generalization & make\_toast & 72.0 & 76.0 & 80.0 & 84.0 \\
Generalization & arrange\_largest\_number & 96.0 & 97.6 & 76.0 & 85.0 \\
Generalization & sort\_nesting\_dolls\_by\_size & 80.0 & 80.0 & 68.0 & 68.0 \\
Generalization & store\_laptop\_and\_headphones & 72.0 & 78.4 & 64.0 & 72.0 \\
Generalization & stack\_blocks & 88.0 & 89.8 & 92.0 & 93.2 \\
Memory & cover\_blocks & 100.0 & 100.0 & -- & -- \\
Memory & match\_and\_pick\_from\_conveyor & 90.0 & 90.0 & -- & -- \\
Memory & swap\_blocks & 98.0 & 98.0 & -- & -- \\
Memory & swap\_T & 92.0 & 92.0 & -- & -- \\
Memory & press\_by\_number & 100.0 & 100.0 & -- & -- \\
Memory & imitate\_sorting\_sequence & 76.0 & 81.4 & -- & -- \\
Precision & fasten\_screws & 98.0 & 99.0 & -- & -- \\
Precision & plug\_in\_charger & 94.0 & 94.0 & -- & -- \\
Precision & insert\_tubes & 90.0 & 93.6 & -- & -- \\
Precision & pour\_balls\_into\_vase & 90.0 & 90.0 & -- & -- \\
Precision & play\_Xylophone & 96.0 & 96.0 & -- & -- \\
Precision & deposit\_coin & 88.0 & 88.8 & -- & -- \\
Precision & insert\_key & 82.0 & 84.7 & -- & -- \\
Precision & build\_tower & 80.0 & 83.6 & -- & -- \\
Long-horizon & fill\_pen\_holder & 44.0 & 64.8 & -- & -- \\
Long-horizon & classify\_objects & 90.0 & 93.5 & -- & -- \\
Long-horizon & put\_bottles\_into\_dustbin & 80.0 & 86.8 & -- & -- \\
Long-horizon & play\_tic\_tac\_toe & 88.0 & 97.0 & -- & -- \\
Long-horizon & fill\_egg\_holder & 40.0 & 61.3 & -- & -- \\
Long-horizon & organize\_table & 30.0 & 76.5 & -- & -- \\
Long-horizon & make\_kong & 100.0 & 100.0 & -- & -- \\
Long-horizon & play\_stacking\_toy & 72.0 & 85.8 & -- & -- \\
Open instruction & align\_blocks & 98.0 & 98.0 & -- & -- \\
Open instruction & general\_pickup & 78.0 & 78.0 & -- & -- \\
Open instruction & solve\_equation & 86.0 & 86.0 & -- & -- \\
Open instruction & stack\_blocks\_by\_language & 98.0 & 98.4 & -- & -- \\
Open instruction & classify\_objects\_by\_language & 80.0 & 85.6 & -- & -- \\
Open instruction & pick\_from\_conveyor\_by\_image & 70.0 & 70.0 & -- & -- \\
Open instruction & store\_tools\_in\_toolbox & 56.0 & 87.0 & -- & -- \\
Open instruction & pour\_by\_language & 100.0 & 100.0 & -- & -- \\
\bottomrule
\end{longtable}

}

\section{Seed-2 Rollouts}
\label{app:rollouts}
{\centering
\setlength{\tabcolsep}{0.6pt}\renewcommand{\arraystretch}{0.6}
\begin{tabular}{cccc}
\includegraphics[width=0.19\textwidth]{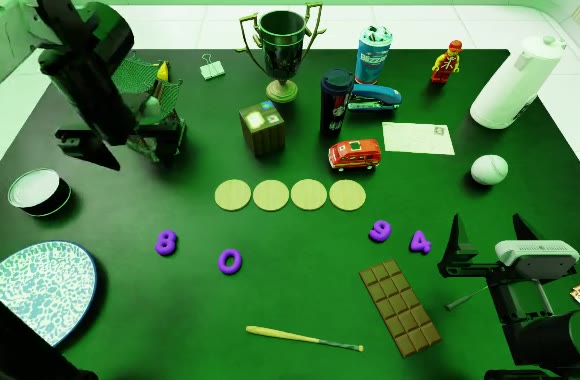} & \includegraphics[width=0.19\textwidth]{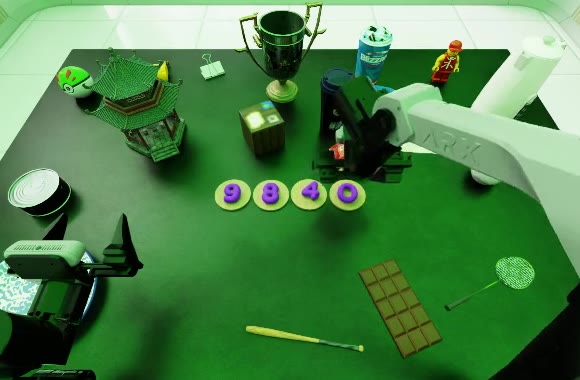} &
\includegraphics[width=0.19\textwidth]{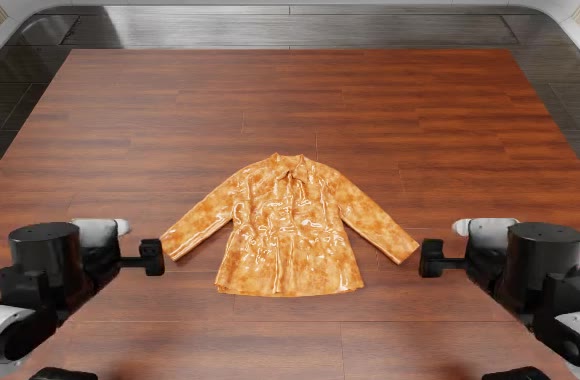} & \includegraphics[width=0.19\textwidth]{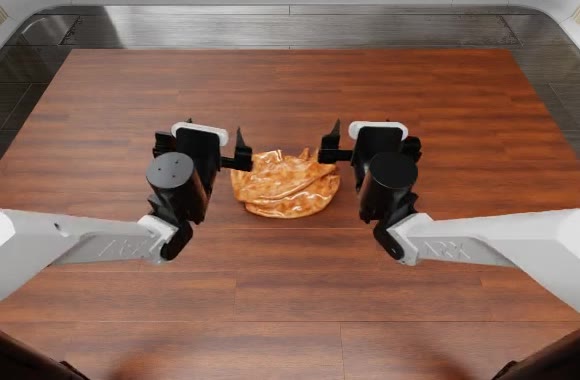} \\
\multicolumn{2}{c}{\scriptsize\textbf{arrange largest number (random)}, 26\,s} & \multicolumn{2}{c}{\scriptsize\textbf{fold clothes}, 15\,s} \\[3pt]
\includegraphics[width=0.19\textwidth]{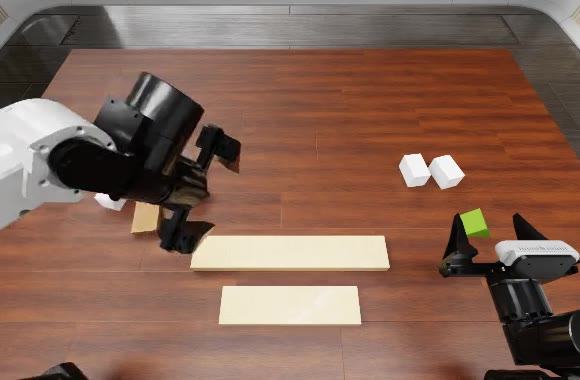} & \includegraphics[width=0.19\textwidth]{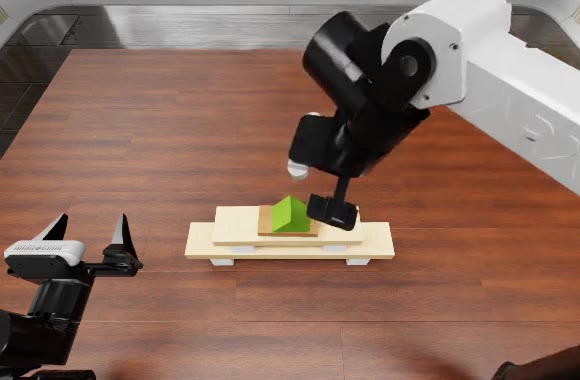} &
\includegraphics[width=0.19\textwidth]{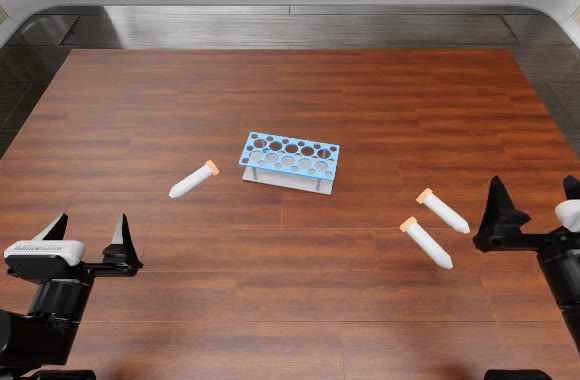} & \includegraphics[width=0.19\textwidth]{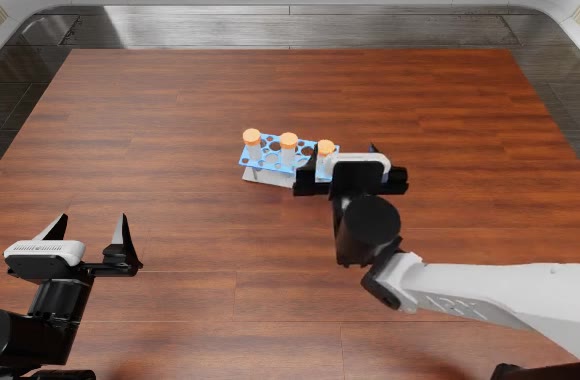} \\
\multicolumn{2}{c}{\scriptsize\textbf{build tower}, 32\,s} & \multicolumn{2}{c}{\scriptsize\textbf{insert tubes}, 17\,s} \\[3pt]
\includegraphics[width=0.19\textwidth]{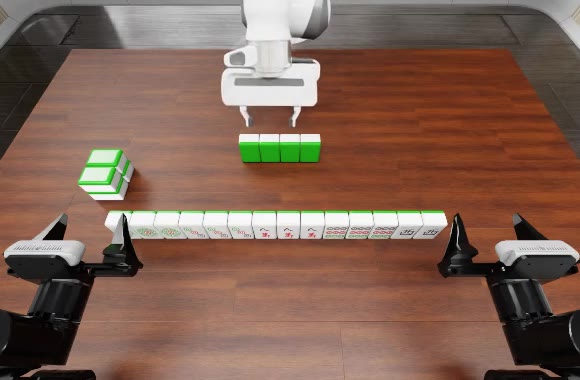} & \includegraphics[width=0.19\textwidth]{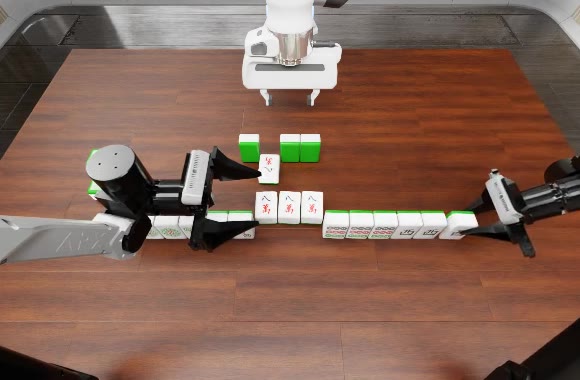} &
\includegraphics[width=0.19\textwidth]{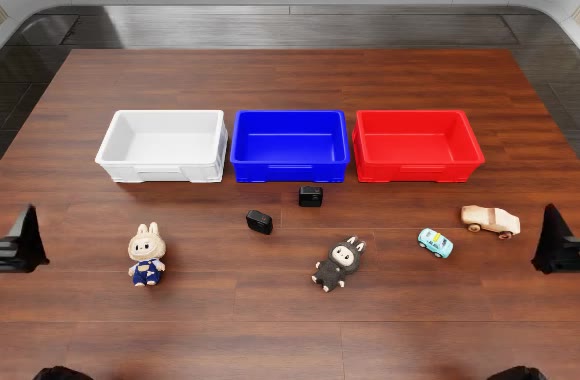} & \includegraphics[width=0.19\textwidth]{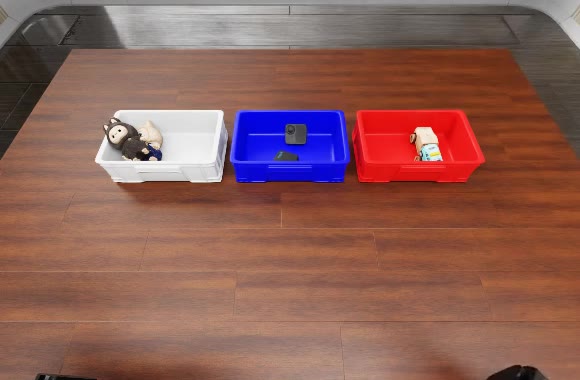} \\
\multicolumn{2}{c}{\scriptsize\textbf{make kong}, 19\,s} & \multicolumn{2}{c}{\scriptsize\textbf{classify objects}, 21\,s} \\[3pt]
\includegraphics[width=0.19\textwidth]{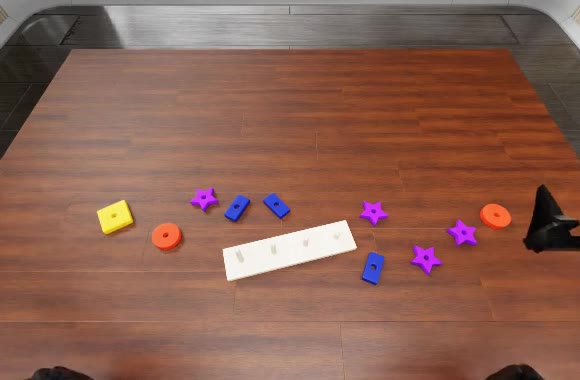} & \includegraphics[width=0.19\textwidth]{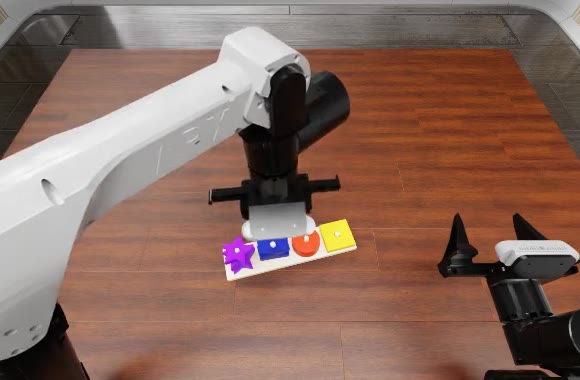} &
\includegraphics[width=0.19\textwidth]{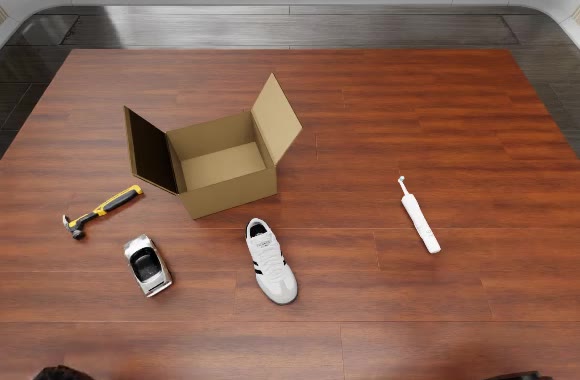} & \includegraphics[width=0.19\textwidth]{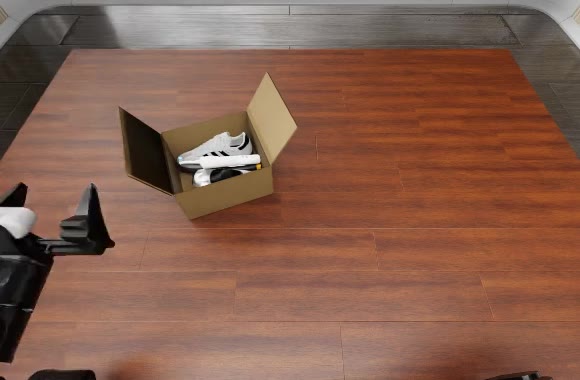} \\
\multicolumn{2}{c}{\scriptsize\textbf{play stacking toy}, 42\,s} & \multicolumn{2}{c}{\scriptsize\textbf{pack objects into box}, 32\,s} \\[3pt]
\end{tabular}

\captionof{figure}{\textbf{Seed-2 successes of the policy}, showing the first and last head-camera frames of one episode per task, with its simulated duration. Memory tasks look alike at start and end and are omitted.}
\label{fig:rollouts_app}
\par}

\end{document}